\documentclass[11pt]{article}
\usepackage[margin=1in]{geometry}
\usepackage{amsmath,amssymb,booktabs,graphicx,hyperref,natbib,xcolor}
\hypersetup{hypertexnames=false}
\usepackage{algorithm,algorithmic}
\usepackage{longtable}
\usepackage{amsthm}
\newtheorem{proposition}{Proposition}

\newtheorem{assumption}{Assumption}
\usepackage[T1]{fontenc}
\usepackage{enumitem}

\setlist[enumerate]{topsep=4pt}
\newcommand{\method}{MF-DRO}
\newcommand{\dro}{DRO}
\newcommand{\xs}{\mathbf{x}}
\newcommand{\fH}{f_{\mathrm{H}}}

\newcommand{\st}{\mathbf{s}}
\newcommand{\at}{\mathbf{a}}
\newcommand{\GP}{\mathrm{GP}}
\newcommand{\roi}{\hat{\mathcal{X}}}
\newcommand{\Bsim}{\mathcal{B}_{\mathrm{sim}}}
\newcommand{\Rtar}{R_{\mathrm{target}}}
\newcommand{\Btar}{B_{\mathrm{target}}}
\newcommand{\btg}{B}                              
\newcommand{\eul}{\gamma_{\mathrm{E}}}

\title{Non-Myopic Multi-Fidelity Bayesian Optimization \\
via Direct Regret Optimization}
\author{
  \begin{tabular}[t]{c}
    \textbf{Yuru Cui}\\
    Department of Computer Science\\
    University of Chicago\\
    Chicago, IL 60637\\
    \texttt{yuru@uchicago.edu}
  \end{tabular}
  \hspace{2em}
  \begin{tabular}[t]{c}
    \textbf{Yuxin Chen}\\
    Department of Computer Science\\
    University of Chicago\\
    Chicago, IL 60637\\
    \texttt{chenyuxin@uchicago.edu}
  \end{tabular}
}
\date{}

\begin{document}
\maketitle

\begin{abstract}
Multi-fidelity Bayesian optimization combines cheap, approximate evaluations
of an expensive black-box function with costly, accurate ones. Most
multi-fidelity methods are myopic, and choose each query with a fixed acquisition function. We propose \method, which extends the non-myopic single-fidelity method Direct Regret Optimization (\dro) to multiple fidelities, learning both the fidelity and the location of the next query. In each loop, \method\ simulates trajectories that
switch between fidelities on an ensemble of Kennedy--O'Hagan Gaussian
processes, and trains a decision transformer with a fidelity head and a
location head on these trajectories. The simulations are generated by rules
(teachers) of different strength, from a max-value entropy acquisition to a
uniformly random rule. Each trajectory is labeled by the information it provides
about the optimum as the return. The transformer, conditioned on a high target
return, proposes several real queries per loop, and the length of this
sequence adapts to the reliability of the surrogate's predictions. All
training data are simulated, so the budget is spent only on the queries the
transformer proposes. \method\ is among the best methods on every benchmark, across synthetic
problems of 2 to 10 dimensions with two and four fidelities and a materials
band-gap screen.
\end{abstract}

\section{Introduction}
\label{sec:intro}

Many scientific and engineering problems offer several ways to evaluate a
design that trade accuracy against cost: cheap but approximate queries and
expensive but accurate queries. We refer to these as multi-fidelity problems. In
multi-fidelity Bayesian optimization, the goal is to find the optimum of the
expensive high-fidelity objective within a limited evaluation budget. Cheap
queries suffice to rule out poor regions, while expensive queries are needed to
confirm promising regions. A good policy must therefore decide both the fidelity and the location of next query.

Most existing multi-fidelity methods are myopic: they choose each query to
maximize a one-step criterion \citep{takeno2020mfmes}. This is misaligned with
the actual goal, the quality of the final recommendation (e.g. the simple
regret). However, planning several steps ahead exactly is intractable.

Direct Regret Optimization (\dro) \citep{zhang2025dro} sidesteps this by
learning a non-myopic policy from simulation. It uses surrogate
models to simulate many future query sequences, labels each with the return it
achieves, and trains a Decision Transformer \citep{chen2021dt} on them to propose the next query.

We introduce \method, which extends this framework to the multi-fidelity
setting. \method\ maintains an ensemble of multi-fidelity Gaussian process
surrogates. At each iteration it simulates sequences of location and fidelity
decisions on these surrogates. The sequences are generated by several rules,
which we call teachers, that differ in how strongly they explore. Each
simulated sequence is labeled with the return it achieves and the cost it
spends. A transformer is trained on these sequences, and then conditioned on a
high target return and the remaining cost to propose the next real query and
its fidelity.

We make the following contributions:
\begin{itemize}\setlength{\itemsep}{1pt}
  \item We extend \dro\ to multiple fidelities. \method\ simulates
  trajectories that switch between fidelities on an ensemble of
  Kennedy--O'Hagan Gaussian processes \citep{Kennedy_2000}, which link any
  number of fidelities, and trains a decision transformer with an added
  fidelity head to choose both the location and the fidelity of each real
  query.
  \item We generate the simulated trajectories with three teachers of
  different strength---a max-value entropy acquisition, a cost-balanced
  two-phase schedule, and a uniformly random rule---and label each
  trajectory by its MES return, the reduction in the entropy of the optimal
  value from the current step to the end. The random teacher gives the
  returns the contrast needed for conditioning, and the MES return is
  nonzero on every step and comparable between fidelities.
  \item We let the policy propose multiple real queries per loop, so
  the non-myopic plan learned from the simulated trajectories is carried
  out rather than discarded after one step. A surprise rule adapts the
  episode length to the surrogate's predictive accuracy: episodes grow
  while real observations match the surrogate's predictions and shrink when they do not.
  \item We evaluate \method\ against four multi-fidelity acquisition
  functions and single-fidelity \dro\ on four synthetic problems of 2 to 10
  dimensions with two and four fidelities, and on a real-world problem, with cost ratios from
  $1{:}2$ to $1{:}10$. \method\ is the only method that ranks in the top three
  by mean regret on every benchmark, and it has the lowest mean on Ackley and
  band gap.
\end{itemize}

\begin{figure}[t]
    \centering
    \includegraphics[width=0.75\linewidth]{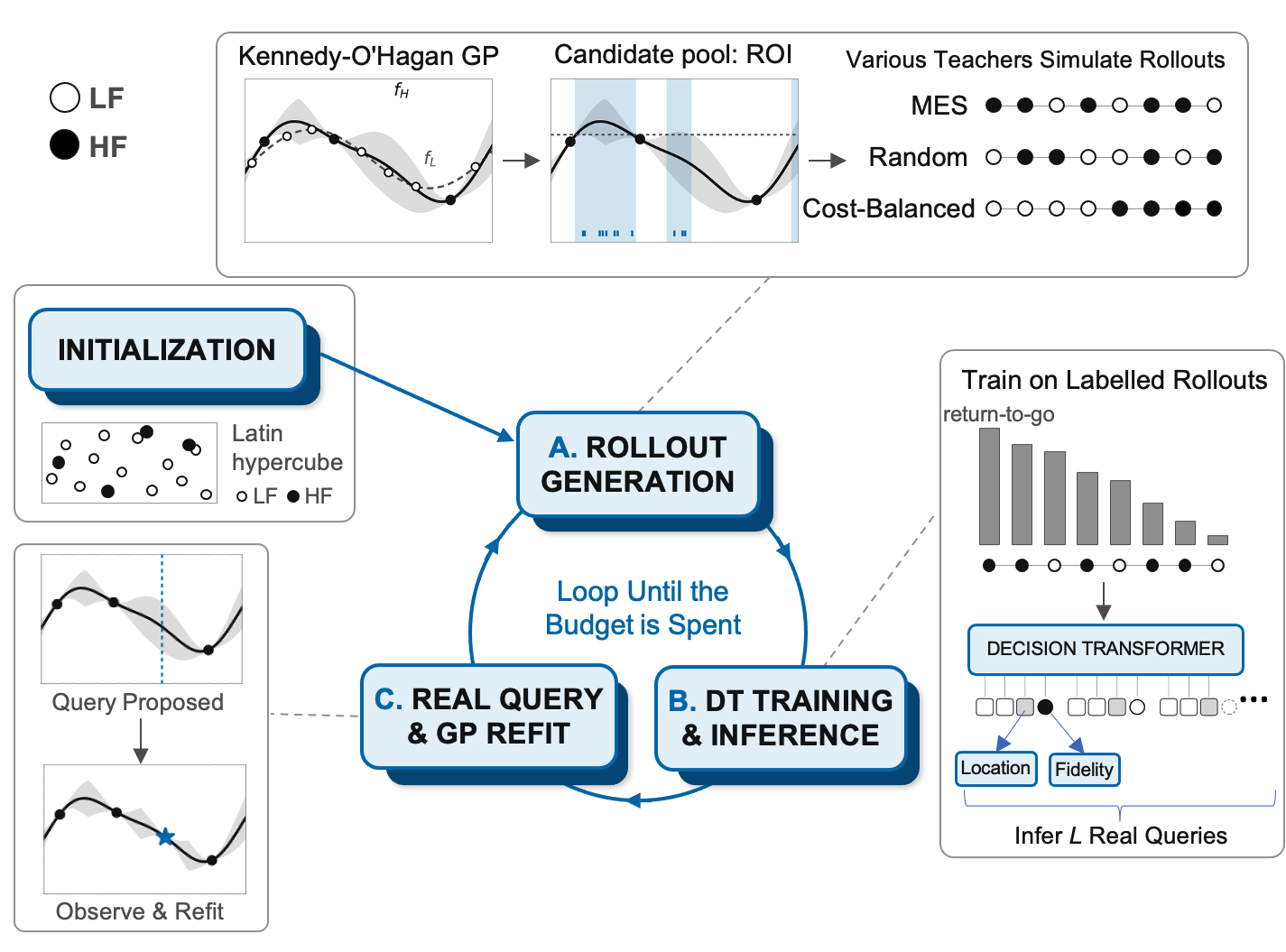}
\caption{The full pipeline of \method: rollout generation, training and
inference of the transformer, and real queries with the surrogate update.}
\label{fig:pipeline}
\end{figure}

\section{Related work}
\label{sec:related}

\paragraph{Multi-fidelity Bayesian optimization.}
Multi-fidelity methods pair a surrogate that links the fidelities with an
acquisition function that scores a query at each fidelity per unit cost
\citep{do2025mfboreview}. The surrogates are mostly Gaussian processes: the
autoregressive model of \citet{Kennedy_2000} and its recursive form
\citep{Le_Gratiet_2014}, which \method\ uses, or one model over the input and
the fidelity jointly \citep{kandasamy2017boca,wu2019mfkg}. The acquisition
functions extend single-fidelity criteria: expected improvement
\citep{huang2006mfei}, confidence bounds
\citep{kandasamy2016mfgpucb,kandasamy2017boca}, knowledge gradient
\citep{poloczek2017misokg,wu2019mfkg}, mutual information
\citep{song2019mfmigreedy} and max-value entropy
\citep{takeno2020mfmes,moss2021gibbon}. In all of them the fidelity follows
from a fixed rule, a ratio of gain to cost or a threshold on the uncertainty
of the cheaper model, applied one query at a time. \method\ uses one of these
criteria, MF-MES, as a teacher and as the unit of its return, and learns the
choice of fidelity from simulated sequences.

\paragraph{Non-myopic Bayesian optimization.}
A one-step criterion ignores the value of the remaining budget.
Lookahead methods approximate the multi-step problem at decision time, by
predicting the future steps \citep{gonzalez2015glasses} or by optimizing a
multi-step scenario tree in one shot \citep{jiang2020nonmyopic};
reinforcement learning has been used to learn a multi-step acquisition policy
\citep{cheon2024earlbo}, and \citet{difiore2024nm2bo} propose a non-myopic
acquisition for the multi-fidelity setting. \dro\ \citep{zhang2025dro}
simulates whole query sequences on the surrogate and trains a decision
transformer on them, so the lookahead is learned from data. \method\ extends
this approach to several fidelities, where a sequence must also budget its
cost, and changes how the simulated data are generated, labeled and selected for training
(Section~\ref{sec:discussion}).

\paragraph{Learned and amortized optimizers.}
Another line of work learns the optimizer from data: transformers trained across tasks
to propose queries \citep{chen2022optformer,maraval2023nap}, prior-data fitted
networks as surrogates \citep{muller2023pfns4bo}, and reinforcement learning
of acquisition policies for multi-objective problems
\citep{hung2025boformer}. These methods are trained once across many tasks.
\dro\ and \method\ train within the task, on trajectories simulated from the
current surrogate, and use no meta-training data.

\paragraph{Return-conditioned policies.}
Decision transformers \citep{chen2021dt} act by conditioning on a target
return. Return conditioning is unreliable when transitions are stochastic,
because a high return may reflect transition noise rather than the quality of the actions
\citep{brandfonbrener2022rcsl,paster2022esper}; proposed remedies condition on
expected or aligned returns
\citep{paster2022esper,yang2022doc,tanaka2024radt} or add a value-based term
\citep{wang2024cgdt}. A Bayesian-optimization simulator is such a setting: the
transitions are sampled fantasy observations, and the first action accounts for
little of the variance in a rollout's return (Section~\ref{sec:discussion}). \method\
addresses this through the teacher mix and the episode mechanism: teachers of different strength
produce returns that separate informative from uninformative behavior (Section~\ref{sec:mechanism}), and the
policy executes several steps of a sequence per loop, so it uses more than the first
step of each trajectory.

\section{Problem Formulation}
\label{sec:problem}

\paragraph{Setting.}
We maximize an expensive black-box function $f:\mathcal{X}\to\mathbb{R}$ over
a domain $\mathcal{X}\subset\mathbb{R}^d$. The same design can also be
evaluated through $M-1$ cheaper approximations of $f$. We index all $M$
evaluation sources by a fidelity $\ell\in\{1,\dots,M\}$ and write
$f_\ell:\mathcal{X}\to\mathbb{R}$ for the function at fidelity $\ell$. The
fidelities are ordered by increasing accuracy and cost, and the target is the
highest one, $f=f_M$.

\paragraph{Queries, cost and budget.}
A query is a pair $(\xs,\ell)$ of a location $\xs\in\mathcal{X}$ and a fidelity
$\ell\in\{1,\dots,M\}$. It returns the observation $y=f_\ell(\xs)$ and costs
$c_\ell$, with $c_1<c_2<\dots<c_M$. Optimization starts from an initial design
$\mathcal{D}_0$ of $n_\ell$ evaluations at each fidelity $\ell$, with
$n_M\ge1$, and then proceeds sequentially. At step $t=1,2,\dots$ a policy $\pi$
maps the data collected so far to the next location and fidelity,
\begin{equation}
  (\xs_t,\ell_t)=\pi(\mathcal{D}_{t-1}),\qquad
  \mathcal{D}_t=\mathcal{D}_{t-1}\cup\{(\xs_t,\ell_t,y_t)\},
  \label{eq:policy}
\end{equation}
and the cost spent after the initial design is
$C_t=\sum_{s=1}^{t}c_{\ell_s}$. The run ends at the last step
$T_B=\max\{t:\,C_t\le B\}$ that fits in the budget $B$.

\paragraph{Objective.}
We want to find $\xs_\star\in\arg\max_{\xs\in\mathcal{X}}f_M(\xs)$, the design
that maximizes the function of the highest fidelity, and we write
$f_\star=f_M(\xs_\star)$ for the optimal value. After $t$ steps, the best value
found is the largest highest-fidelity value among the points queried at
fidelity $M$, and the \textit{simple regret} is the gap between the optimal
value and this best value,
\begin{equation}
  r_t \;=\; f_\star-\max_{(\xs,\ell,y)\in\mathcal{D}_t:\;\ell=M}f_M(\xs).
  \label{eq:regret}
\end{equation}
Only queries at the highest fidelity count toward the regret. The goal is a policy with small expected simple
regret once the budget is exhausted,
\begin{equation}
  \min_{\pi}\;\mathbb{E}\bigl[r_{T_B}\bigr]
  \quad\text{subject to}\quad C_{T_B}\le B,
  \label{eq:objective}
\end{equation}
where the expectation is over the initial design and any randomness in the
policy. Eq.~\eqref{eq:objective} depends on the whole sequence of $T_B$
queries, so a query is valuable for both its immediate return and the information it reveals about the optimum.
\section{Method}
\label{sec:method}

A decision transformer \citep{chen2021dt} is trained on trajectories
$(R_0,\st_0,\at_0,R_1,\st_1,\at_1,\dots)$, where $R_\tau$ is the return-to-go
and $\st_\tau$ the state, to predict the action $\at_\tau$ from the prefix.
\dro\ \citep{zhang2025dro} simulates such trajectories on an ensemble of
Gaussian processes, trains the transformer on them, and queries the real
objective at the point the transformer proposes. \method\ keeps this loop and
extends it to $M$ fidelities. After initialization
(Section~\ref{sec:init}), one loop has three stages
(Algorithm~\ref{alg:mfdro}, Figure~\ref{fig:pipeline}):
A. rollout generation
(Section~\ref{sec:rollouts}); B. training and inference of the transformer
(Section~\ref{sec:policy}); C. the real queries with the surrogate update
(Section~\ref{sec:update}).
Derivations are in Appendix~\ref{app:proofs} and implementation details are in
Appendix~\ref{app:impl}.

\begin{algorithm}[t]
\caption{Multi-Fidelity Direct Regret Optimization (\method)}
\label{alg:mfdro}
\begin{algorithmic}[1]
\REQUIRE initial dataset $\mathcal{D}_0$; costs $c_1<\dots<c_M$; budget $B$; ensemble size $J$; rollouts per GP $K$; rollout length $L$; surprise threshold $\kappa$
\STATE $t\leftarrow1$; \; $E\leftarrow1$
\WHILE{the budget $B$ is not exhausted}
  \STATE \textbf{Fit/Update GPs}: fit $\GP_j$ for $j=1,\dots,J$ using $\mathcal{D}_{t-1}$.
  \STATE \textbf{Identify ROI}: $\roi_{j,t}\leftarrow\{\xs\in\mathcal{X}\mid\mathrm{UCB}_{j,t}(\xs)\ge\max_{\xs'\in\mathcal{X}}\mathrm{LCB}_{j,t}(\xs')\}$ using $\GP_j$.
  \STATE \textbf{Initialize} simulation buffer $\Bsim\leftarrow\{\}$.
  \FOR{$j=1$ to $J$}
    \FOR{$k=1$ to $K$}
      \STATE Simulate rollout $\mathcal{T}_{j,k}=\{(\st_\tau,\at_\tau,R_\tau,B_\tau)\}_{\tau=0}^{L-1}$ using $\GP_j$,
      \STATE with $\at_\tau=(\xs_\tau,\ell_\tau)$ chosen by a teacher over $\roi_{j,t}\times\{1,\dots,M\}$.
      \STATE Add $\mathcal{T}_{j,k}$ to $\Bsim$.
    \ENDFOR
  \ENDFOR
  \STATE \textbf{Train/Update Decision Transformer} using trajectories in $\Bsim$.
  \FOR{$e=0$ to $E-1$, while the budget $B$ is not exhausted}
    \STATE \textbf{Infer Next Query} $(\xs_t,\ell_t)\leftarrow\mathrm{DecisionTransformer}(\st_t,\ \Rtar^{(e)},\ \Btar^{(e)})$.
    \STATE Evaluate $y_t=f_{\ell_t}(\xs_t)$ and augment real data $\mathcal{D}_t\leftarrow\mathcal{D}_{t-1}\cup\{(\xs_t,\ell_t,y_t)\}$.
    \STATE $\zeta\leftarrow|y_t-\mu_{\ell_t}(\xs_t)|/\sigma_{\ell_t}(\xs_t)$; \; $t\leftarrow t+1$.
    \STATE \textbf{if} $\zeta>\kappa$ \textbf{then} end the episode.
    \STATE Condition every $\GP_j$ on the new observation.
  \ENDFOR
  \STATE $E\leftarrow\max(\lfloor E/2\rfloor,1)$ if the episode ended early, else $E\leftarrow\min(E+1,L)$.
\ENDWHILE
\end{algorithmic}
\end{algorithm}

\subsection{Initialization}
\label{sec:init}

\paragraph{Initial sampling.}
The initial dataset $\mathcal{D}_0$ is drawn by Latin hypercube sampling
\citep{McKay_1979}, independently at each fidelity.

\paragraph{Surrogate initialization.}
\method\ maintains an ensemble $\GP_1,\dots,\GP_J$ of the surrogate in
Section~\ref{sec:rollouts}. The members see the same data and are initialized with different hyperparameters, and every
refit restarts from the member's own values, so the members stay distinct.

\subsection{Rollout Generation}
\label{sec:rollouts}

Each loop simulates $K$ trajectories of $L$ queries on every ensemble member.
At each step of a rollout, a \textit{teacher} picks a location from a pool of
candidates (constrained to the ROI) and a fidelity, and the observation is
drawn from the posterior of the surrogate. Each step of the finished rollout
is then labeled with its return-to-go, budget-to-go and state for training.

\paragraph{Surrogate.}
\label{sec:surrogate}
Each member $\GP_j$ is the autoregressive model of \citet{Kennedy_2000} over
the $M$ fidelities,
\begin{equation}
  f_1(\xs)=\delta_1(\xs),\qquad
  f_\ell(\xs)=\rho_{\ell-1}\,f_{\ell-1}(\xs)+\delta_\ell(\xs),\quad \ell=2,\dots,M,
  \label{eq:ko}
\end{equation}
where the discrepancy $\delta_\ell$ is the part of fidelity $\ell$ that the
fidelity below does not explain.

\begin{assumption}[Kennedy--O'Hagan model, recursive form]
\label{ass:ko}
\leavevmode
\begin{enumerate}
\item \emph{Markov property.} For $\ell\ge2$ and $\xs'\neq\xs$,
$\mathrm{Cov}\bigl(f_\ell(\xs),f_{\ell-1}(\xs')\mid f_{\ell-1}(\xs)\bigr)=0$:
once $f_{\ell-1}(\xs)$ is known, no other value of $f_{\ell-1}$ says more about
$f_\ell(\xs)$ \citep{Kennedy_2000}.
\item \emph{Independent discrepancies.} $\delta_1,\dots,\delta_M$ are
independent Gaussian processes, $\delta_\ell$ with constant mean $\eta_\ell$
and kernel $k_\ell$.
\item \emph{Gaussian observations.} A query $(\xs,\ell)$ returns
$y=f_\ell(\xs)+\epsilon$ with independent
$\epsilon\sim\mathcal{N}(0,\sigma_{n,\ell}^2)$.
\item \emph{Plug-in hyperparameters.} The couplings, means, kernel parameters
and noise variances, collected in $\theta$, are estimated from the data and
then treated as known.
\item \emph{Recursive conditioning.} When $\delta_\ell$ is conditioned on the
data of fidelity $\ell$, $f_{\ell-1}$ at those locations is replaced by its
posterior mean \citep{Le_Gratiet_2014}; this is exact when every location
evaluated at fidelity $\ell$ is also evaluated at fidelity $\ell-1$.
\end{enumerate}
\end{assumption}

Let $X_\ell$ and $\mathbf{y}_\ell$ be the locations and observations of
fidelity $\ell$ in the data $\mathcal{D}$, and
$\mathbf{K}_\ell=k_\ell(X_\ell,X_\ell)+\sigma_{n,\ell}^2\mathbf{I}$. Each
discrepancy is a Gaussian process on the residuals of its own fidelity,
\begin{equation}
  \mathbf{r}_1=\mathbf{y}_1,\qquad
  \mathbf{r}_\ell=\mathbf{y}_\ell-\rho_{\ell-1}\,\mu_{\ell-1}(X_\ell)\quad(\ell\ge2),
  \label{eq:residual}
\end{equation}
with posterior mean and covariance
\begin{equation}
\begin{aligned}
  m_\ell(\xs)&=\eta_\ell+k_\ell(\xs,X_\ell)\,\mathbf{K}_\ell^{-1}(\mathbf{r}_\ell-\eta_\ell\mathbf{1}),\\
  v_\ell(\xs,\xs')&=k_\ell(\xs,\xs')-k_\ell(\xs,X_\ell)\,\mathbf{K}_\ell^{-1}k_\ell(X_\ell,\xs').
\end{aligned}
\label{eq:delta-post}
\end{equation}
The posterior of every fidelity follows from Eq.~\eqref{eq:ko} by recursion,
started at $\mu_1=m_1$ and $\sigma_1^2=v_1$:
\begin{equation}
\begin{aligned}
  \mu_\ell(\xs)&=\rho_{\ell-1}\,\mu_{\ell-1}(\xs)+m_\ell(\xs),\\
  \sigma_\ell^2(\xs)&=\rho_{\ell-1}^2\,\sigma_{\ell-1}^2(\xs)+v_\ell(\xs,\xs).
\end{aligned}
\label{eq:posterior}
\end{equation}
Applying Eq.~\eqref{eq:ko} repeatedly from
fidelity $\ell$ up to $M$ expresses the target fidelity as a scaled copy of $f_\ell$ plus
the discrepancies above it,
\begin{equation}
  f_M(\xs)=\lambda_\ell\,f_\ell(\xs)+\sum_{i>\ell}\lambda_i\,\delta_i(\xs),
  \label{eq:unroll}
\end{equation}
with $\lambda_\ell=\rho_\ell\,\rho_{\ell+1}\cdots\rho_{M-1}$ and $\lambda_M=1$. The
coefficient $\lambda_\ell$ is the change of $f_M(\xs)$ per unit change of
$f_\ell(\xs)$, and the sum is independent of $f_\ell$. Therefore
\begin{equation}
\begin{aligned}
  \mathrm{Cov}\bigl(f_\ell(\xs),f_M(\xs)\mid\mathcal{D}\bigr)&=\lambda_\ell\,\sigma_\ell^2(\xs),\\
  \sigma_{M\mid\ell}^2(\xs)=\sigma_M^2(\xs)-\lambda_\ell^2\sigma_\ell^2(\xs)&=\sum_{i>\ell}\lambda_i^2\,v_i(\xs,\xs),
\end{aligned}
\label{eq:coupling}
\end{equation}
where
$\sigma_{M\mid\ell}^2(\xs)=\mathrm{Var}\bigl(f_M(\xs)\mid f_\ell(\xs),\mathcal{D}\bigr)$
is the variance of $f_M(\xs)$ that remains once $f_\ell(\xs)$ is known (Appendix~\ref{app:proofs}).

A rollout uses this posterior in two operations. 

\emph{Sampling:} once the
teacher has chosen $(\xs_\tau,\ell_\tau)$, the simulated observation is drawn
from the posterior predictive given the data $\mathcal{D}^{(\tau)}$ of the
rollout so far,
\begin{equation}
  y_\tau\sim\mathcal{N}\bigl(\mu_{\ell_\tau}(\xs_\tau),\
  s_{\ell_\tau}^2(\xs_\tau)\bigr),
  \label{eq:fantasy}
\end{equation}
where $s_\ell^2$ follows the recursion of Eq.~\eqref{eq:posterior} with
$v_i+\sigma_{n,i}^2$ in place of $v_i$: every discrepancy up to fidelity $\ell$
is drawn with its observation noise.
\emph{Updating:} the hyperparameters $\theta$ stay frozen at the values fitted
on the real data, and the simulated observation is added to the data of its
fidelity. For an observation at fidelity $\ell$:
\begin{enumerate}[label=(\roman*),topsep=2pt,itemsep=0pt]
\item The lower discrepancies $\delta_1,\dots,\delta_{\ell-1}$ are unchanged.
\item $\delta_\ell$ is conditioned on the new observation. The location
$\xs_\tau$ is appended to $X_\ell$ and the residual
$y_\tau-\rho_{\ell-1}\mu_{\ell-1}(\xs_\tau)$ to $\mathbf{r}_\ell$, and
$\mathbf{K}_\ell$ is extended by the kernel values between $\xs_\tau$ and the
existing locations in $X_\ell$. Eq.~\eqref{eq:delta-post} with the augmented
quantities gives the new $m_\ell$ and $v_\ell$, and
Eq.~\eqref{eq:posterior} the new $\mu_\ell$ and $\sigma_\ell$.
\item For every higher fidelity $i>\ell$, $X_i$ are unchanged,
so $\mathbf{K}_i$ and $v_i$ are unchanged. The residuals $\mathbf{r}_i$ of
Eq.~\eqref{eq:residual} are recomputed with the new $\mu_{i-1}$, which
changes $m_i$, and Eq.~\eqref{eq:posterior} gives the new $\mu_i$ and
$\sigma_i$.
\end{enumerate}
An observation therefore updates its own fidelity and every fidelity above it.

\paragraph{Region Of Interest (ROI).}
\label{sec:roi}
Each rollout draws its candidate pool $\mathcal{C}$ from the region of
interest of \dro\ \citep{zhang2025dro}, defined by
\begin{equation}
  \roi_{j,t}=\Bigl\{\xs\in\mathcal{X}:\ \mathrm{UCB}_{j,t}(\xs)\ \ge\
  \max_{\xs'\in\mathcal{X}}\mathrm{LCB}_{j,t}(\xs')\Bigr\},
  \label{eq:roi}
\end{equation}
with $\mathrm{UCB}_{j,t}=\mu_M+\beta_t^{1/2}\sigma_M$ and
$\mathrm{LCB}_{j,t}=\mu_M-\beta_t^{1/2}\sigma_M$ under $\GP_j$.
While \dro\ fixes $\beta_t$, we choose the
$\beta_t$ at which a fixed fraction $q$ of uniform draws is admitted, so the
pool is equally concentrated at every stage.

\paragraph{Teachers.}
A teacher chooses the action $\at_\tau=(\xs_\tau,\ell_\tau)$ at every step of
a rollout. \method\ uses three teachers and splits the $K$ rollouts of each
member among them.

\emph{Random teacher.} The location is drawn uniformly from the pool and the
fidelity uniformly from $\{1,\dots,M\}$. These rollouts exhibit poor exploration with low returns, which lets the decision transformer separate good exploration from bad (Section~\ref{sec:mechanism}).

\emph{MES teacher.} Max-value entropy search \citep{wang2017mes} values an
observation by its mutual information with the optimal value of the objective function, 
$f_\star=\max_{\xs}f_M(\xs)$. For an observation $y$ of fidelity $\ell$ at
$\xs$,
\begin{equation}
  \alpha_\ell(\xs;\mathcal{D})
  = I\bigl(y;\,f_\star\mid\mathcal{D}\bigr)
  = H\bigl[p(y\mid\mathcal{D})\bigr]
    -\mathbb{E}_{f_\star\mid\mathcal{D}}\,H\bigl[p(y\mid\mathcal{D},f_\star)\bigr].
  \label{eq:mes-mi}
\end{equation}
At every step of a rollout the MES teacher picks the query with the largest
gain about the optimum of the highest fidelity per unit cost, jointly over the
pool and the fidelities \citep{takeno2020mfmes}:
\begin{equation}
  (\xs_\tau,\ell_\tau)=\arg\max_{\xs,\ \ell}
  \frac{\alpha_\ell(\xs;\mathcal{D}^{(\tau)})}{c_\ell}.
  \label{eq:teacher}
\end{equation}
Both entropies in Eq.~\eqref{eq:mes-mi} follow from the posterior of
Eq.~\eqref{eq:posterior}. The first is the entropy of a Gaussian,
$\log\bigl(\sqrt{2\pi e}\,\sigma_\ell\bigr)$. The second needs the distribution of
the observation given that the optimal value equals $z$. We
make the same approximation as \citet{wang2017mes}:

\begin{assumption}[Truncation; \citealp{wang2017mes}]
\label{ass:trunc}
Conditioning on the optimal value $f_\star=z$ is replaced by the constraint
$f_M(\xs)\le z$ at the queried location,
\begin{equation*}
  p\bigl(f_\ell(\xs),f_M(\xs)\mid\mathcal{D},f_\star=z\bigr)
  \;\approx\;
  p\bigl(f_\ell(\xs),f_M(\xs)\mid\mathcal{D},\,f_M(\xs)\le z\bigr),
\end{equation*}
and the observation is taken without noise, $y=f_\ell(\xs)$.
\end{assumption}

\begin{proposition}[{Gain per cost at fidelity $\ell$; \citealp{wang2017mes,takeno2020mfmes}}]
\label{prop:mfmes}
Let $\gamma_z=(z-\mu_M)/\sigma_M$, with $\lambda_\ell$ and $\sigma_{M\mid\ell}$ from
Eq.~\eqref{eq:coupling}, all at $\xs$, and let $\phi,\Phi$ be the standard
normal density and distribution function. Under Assumption~\ref{ass:trunc},
the observation $y=f_\ell(\xs)$ given $f_\star=z$ has density, at a value
$u\in\mathbb{R}$,
\begin{equation}
\begin{aligned}
  q_z(u)={}&\underbrace{\frac{1}{\sigma_\ell}\,\phi\Bigl(\frac{u-\mu_\ell}{\sigma_\ell}\Bigr)}_{\text{(A)}}\\
  &\times\underbrace{\Phi\Bigl(\frac{z-\mu_M-\lambda_\ell(u-\mu_\ell)}{\sigma_{M\mid\ell}}\Bigr)}_{\text{(B)}}
  \Big/\underbrace{\Phi(\gamma_z)}_{\text{(C)}},
\end{aligned}
\label{eq:mfmes-density}
\end{equation}
and the score of Eq.~\eqref{eq:teacher}, with the integral taken over all
values $u$ of the observation, is
\begin{equation}
  \frac{\alpha_\ell(\xs;\mathcal{D})}{c_\ell}
  =\frac{1}{c_\ell}\Bigl[\underbrace{\log\bigl(\sqrt{2\pi e}\,\sigma_\ell\bigr)}_{\text{(D)}}
  +\underbrace{\mathbb{E}_{z\sim p(f_\star\mid\mathcal{D})}\int q_z(u)\log q_z(u)\,du}_{\text{(E)}}\Bigr].
  \label{eq:gain}
\end{equation}
At the highest fidelity $\lambda_M=1$ and $\sigma_{M\mid M}=0$, (B) is the
indicator of $u\le z$, and (D)$+$(E) equals
$\mathbb{E}_z\bigl[\gamma_z\phi(\gamma_z)/(2\Phi(\gamma_z))-\log\Phi(\gamma_z)\bigr]$,
the acquisition of \citet{wang2017mes}.
\end{proposition}

\noindent Eq.~\eqref{eq:mfmes-density} is Bayes' rule on the event
$f_M(\xs)\le z$. (A) is the posterior density of $f_\ell(\xs)$ at $u$. (B) is
the probability of the event given $f_\ell(\xs)=u$, because
$f_M(\xs)\mid f_\ell(\xs)=u\sim\mathcal{N}\bigl(\mu_M+\lambda_\ell(u-\mu_\ell),\,\sigma_{M\mid\ell}^2\bigr)$
(Appendix~\ref{app:proofs}). (C) is the probability of the event before
$f_\ell(\xs)$ is known, and it normalizes the density. In
Eq.~\eqref{eq:gain}, (D) is the entropy of the observation under the current
posterior, and (E) is minus its expected entropy once the optimal value is
known, so their sum is the information gain. The expectation over $z$ in (E)
is a mean over maxima of joint posterior draws of $f_M$ on the pool, and for
$\ell<M$ the integral over $u$ is evaluated by Gauss--Hermite quadrature
\citep{golub1969gauss}.

\emph{Cost-balanced teacher.} This teacher fixes the fidelity by a schedule
and uses the gain of Eq.~\eqref{eq:gain} for the location only. The schedule
repeats a phase of $L_{\mathrm{low}}$ queries at the lowest fidelity and a
phase of $L_{\mathrm{high}}$ queries at the highest, with
$L_{\mathrm{low}}\,c_1\approx L_{\mathrm{high}}\,c_M$ so that the two phases
cost the same, and it continues from the fidelities of the latest real
queries. The teacher supplies rollouts that screen the pool at the low fidelity and
confirm promising regions at the high fidelity.

\paragraph{Return-to-go.}
\label{sec:label}
We use an estimated reduction in the entropy of the high-fidelity maximum as a surrogate return for a simulated query sequence. The return-to-go of step $\tau$ is the drop in this entropy from step $\tau$ to the end of the rollout:
\begin{equation}
  R_\tau \;=\; H\bigl[p(f_\star\mid\mathcal{D}^{(\tau)})\bigr]
                 - H\bigl[p(f_\star\mid\mathcal{D}^{(L)})\bigr].
  \label{eq:rtg-def}
\end{equation}
To evaluate the two entropies we follow \citet{wang2017mes}, who model the
posterior of the maximum by a Gumbel distribution $\mathcal{G}(a,b)$,
$\Pr[f_\star<z]=\exp(-e^{-(z-a)/b})$. Its entropy is $\log b+\eul+1$, with
$\eul$ the Euler--Mascheroni constant (Appendix~\ref{app:proofs}). Inserting
the Gumbel distributions fitted at $\mathcal{D}^{(\tau)}$ and $\mathcal{D}^{(L)}$, with
scales $b_\tau$ and $b_L$, in Eq.~\eqref{eq:rtg-def}, the location and the
constant cancel and
\begin{equation}
  R_\tau=\log b_\tau-\log b_L .
  \label{eq:rtg}
\end{equation}
The scale $b_\tau$ is fitted by maximum likelihood to maxima of joint
posterior draws of $f_M$ over the pool $\mathcal{C}$, before every step and
after the last. The return is nonzero on every step, since every
observation changes the posterior of $f_\star$; it can be negative when the
remaining observations increase the fitted entropy. The improvement reward
of \dro\ is zero on most simulated steps.

\paragraph{Budget-to-go.}
\label{sec:btg}
The budget-to-go of step $\tau$ is the cost of the queries from step $\tau$
to the end of the rollout, $B_\tau=\sum_{i=\tau}^{L-1}c_{\ell_i}.$

\paragraph{State.}
The state $\st_\tau$ lists the best value observed at the highest fidelity and
its location, the number of real observations at the highest fidelity so far,
the share of each fidelity among the recent queries, the cost
ratios $c_\ell/c_M$, and, at a fixed set of reference points, the posterior
mean and standard deviation of $f_M$ and the gain per cost
$\alpha_\ell/c_\ell$ of every fidelity.

\subsection{Decision Transformer}
\label{sec:policy}

\paragraph{Training.}
The policy is a causal decision transformer with four tokens per step,
$(R_\tau,\btg_\tau,\st_\tau,\at_\tau)$, where $\at_\tau=(\xs_\tau,\ell_\tau)$.
The action is predicted from the state token by two heads: a location head,
trained with an $L_1$ loss against the location of the teacher, and a fidelity
head, trained with cross-entropy against the fidelity of the teacher (a
sigmoid output for two fidelities, a softmax for more). In every loop the transformer is trained on the
trajectories in $\Bsim$, starting from the weights of the previous loop.

\paragraph{Inference.}
The transformer proposes the next query from the current real state $\st_t$. The target return-to-go and the target budget-to-go are set by the following rule:
\begin{equation}
  \Rtar=\max\Bigl(\max_{i}R_0^{(i)},\ \tfrac12\,\bar R\Bigr),\qquad
  \Btar=\frac{1}{JK}\sum_{i}\btg_0^{(i)},
  \label{eq:targets}
\end{equation}
where $i$ ranges over the trajectories in $\Bsim$ and $\bar R$ is the largest
value of $\max_iR_0^{(i)}$ over all loops so far. $\Rtar$ selects the best
return in the buffer. The buffer mixes teachers with different returns
(Section~\ref{sec:mechanism}), so a high target selects the behavior of the
informative trajectories, and the floor $\tfrac12\bar R$ keeps the target from
collapsing when one buffer is uninformative. $\Btar$ is the mean cost of a
simulated trajectory. The location head gives $\xs_t$, and $\ell_t$ is sampled
from the fidelity head.

\paragraph{Episode.}
The original \dro\ makes one real query per loop, so only the first step of each simulated
trajectory is ever used. \method\ lets the transformer make up to $E$ real
queries in a row before the surrogate is refitted; we call this an episode. At
position $e$ of an episode the transformer receives the $e$ real steps made so
far as context, and the targets are reduced by the return already gained and
the cost already spent in the episode:
\begin{equation}
  \Rtar^{(e)}=\Rtar-\bigl(\log b_0-\log b_e\bigr),\qquad
  \Btar^{(e)}=\max\Bigl(\Btar-\sum_{i<e}c_{\ell_i},\ c_1\Bigr),
  \label{eq:ep-targets}
\end{equation}
where $b_e$ is the Gumbel scale of Eq.~\eqref{eq:rtg} after the first $e$ real
observations of the episode. By Eq.~\eqref{eq:rtg} and the definition of the
budget-to-go (Section~\ref{sec:btg}), the same relations hold between
$(R_e,\btg_e)$ and $(R_0,\btg_0)$ along a simulated trajectory, so the real queries of an episode follow the token
pattern the transformer was trained on.

\subsection{Real Query and Update}
\label{sec:update}

\paragraph{Query and surprise.}
The proposal $(\xs_t,\ell_t)$ is evaluated on the real function at cost
$c_{\ell_t}$. The transformer was trained on rollouts
simulated from the surrogates, so further
queries in an episode remain reliable only while the surrogates predict the
real function. We evaluate the prediction reliability at every real query. Before the observation $y_t$
is added, the surrogate, conditioned on every real observation made so far, predicts the value at $(\xs_t,\ell_t)$ with mean
$\mu_{\ell_t}(\xs_t)$ and standard deviation $\sigma_{\ell_t}(\xs_t)$
(Eq.~\eqref{eq:posterior}). The surprise is the standardized error of this
prediction:
\begin{equation}
  \zeta=\frac{\lvert y_t-\mu_{\ell_t}(\xs_t)\rvert}{\sigma_{\ell_t}(\xs_t)}.
  \label{eq:surprise}
\end{equation}
Under a correct
surrogate $\zeta$ is the absolute value of a standard normal variable, so the
threshold $\kappa$ sets how often a correct surrogate is rejected,
$2(1-\Phi(\kappa))$. The observation is then added to the data, and if
$\zeta>\kappa$, we terminate the episode.

\paragraph{Episode length.}
If an episode is terminated early, the episode length of the next loop is halved,
$E\leftarrow\max(\lfloor E/2\rfloor,1)$; otherwise it grows by one, $E\leftarrow\min(E+1,L)$. Episodes
therefore grow while the surrogate predicts the real observations well and shrink when it does not.

\paragraph{Refitting the surrogates.}
When an episode ends, the hyperparameters of every $\GP_j$ are refitted on
all real data (Appendix~\ref{app:impl}), and the next loop generates new
rollouts from the refitted ensemble.

\section{Experiments}
\label{sec:experiments}

\subsection{Experimental setup}
\label{sec:setup}

\paragraph{Benchmarks.}
We use four synthetic problems and one real-world problem. The synthetic
problems are Currin (2D, costs $1{:}3$) \citep{xiong2013mf}, Hartmann-6 (6D, $1{:}8$) \citep{vanrijn2020mf2}, Borehole (8D, $1{:}2$) \citep{xiong2013mf} and Ackley
(10D, $1{:}5$) \citep{ackleymf2020,ackleymf2024}, each with two fidelities. To
study more fidelities we also use Hartmann-6 with four (costs
$1{:}2{:}4{:}8$), whose fidelities interpolate the coefficient vector of the
function between the low and the high fidelity,
$\alpha(z)=\alpha_{\mathrm{L}}+z\,(\alpha_{\mathrm{H}}-\alpha_{\mathrm{L}})$
with $z\in\{0,\tfrac13,\tfrac23,1\}$.

The real-world problem is to identify a compound with a target band gap from a pool of
5{,}271 candidates for which \citet{chen2021mfdata} report the band gap
under two density-functional approximations: the PBE functional, which we take
as the low fidelity (cost 1), and the more accurate hybrid HSE functional, the
high fidelity (cost 10). The goal is the compound whose HSE gap $E$ is closest
to $1.4$\,eV, so the objective is $1.4-\lvert E-1.4\rvert$. Each compound is
placed in $[0,1]^7$ by seven principal components of its composition
descriptors, and a query returns the value of the nearest compound.

Every run spends a cost of $B=400$ after the initial design. More detailed settings are in
Appendix~\ref{app:setup}.

\paragraph{Baselines.}
We compare with five baselines: MF-MES \citep{takeno2020mfmes},
MF-GP-UCB \citep{kandasamy2016mfgpucb},
MF-MI-Greedy \citep{song2019mfmigreedy},
MF-EI \citep{huang2006mfei},
and SF-\dro\ \citep{zhang2025dro}, which queries the highest fidelity only.
For a given seed, all multi-fidelity methods start from the same initial design.
Implementations are described in Appendix~\ref{app:baselines}.

\paragraph{Evaluation metric.}
Our main metric is the best observed value: the largest value observed so far
at the highest fidelity, in the units of the objective. Queries at lower
fidelities do not count. We also report the simple regret of
Eq.~\eqref{eq:regret}, the gap between the optimal value $f_\star$ and the best
observed value, as a percentage of $\lvert f_\star\rvert$; on Ackley, where
$f_\star=0$, it is in absolute units. The two metrics carry the same information, and
the regret on a logarithmic axis separates methods that are close to the
optimum. Both are plotted against the cost spent after the initial design, as
the mean over ten seeds with a band of one standard error.
Figures~\ref{fig:main} and~\ref{fig:k4} show the best observed value;
Figures~\ref{fig:bandgap}, \ref{fig:teacher}, \ref{fig:label}
and~\ref{fig:episode} show the regret, and the numbers quoted in the text are
regrets at cost 400. Appendix~\ref{app:perseed} lists the simple regret at cost 400 of
every run.

\subsection{Results}
\label{sec:main}

\begin{figure}[t]
\centering
\includegraphics[width=\textwidth]{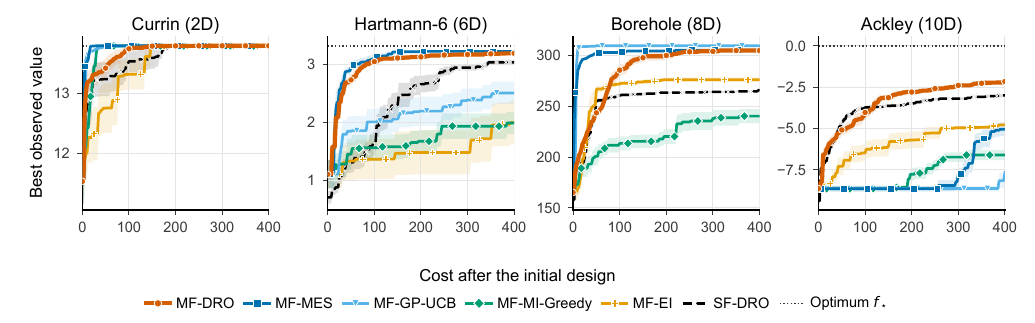}
\caption{Best observed value against cost on the four two-fidelity synthetic
benchmarks: mean over ten seeds, band of one standard error. The dotted line
is the optimal value $f_\star$.}
\label{fig:main}
\end{figure}

\paragraph{Synthetic benchmarks.}
Figure~\ref{fig:main} compares the methods on problems of 2 to 10 dimensions.
At cost 400, \method\ has the lowest regret of all methods on Ackley, is level with MF-MES on Currin and
Borehole, and is second to MF-MES on Hartmann-6. Every baseline has at least one benchmark on which
its regret is more than twice that of \method: MF-MES on Ackley, and
MF-GP-UCB, MF-MI-Greedy, MF-EI and SF-\dro\ on Hartmann-6.
MF-GP-UCB reaches zero regret on Borehole, whose optimum is a vertex of the domain.

\begin{figure}
\centering
\includegraphics[width=\textwidth]{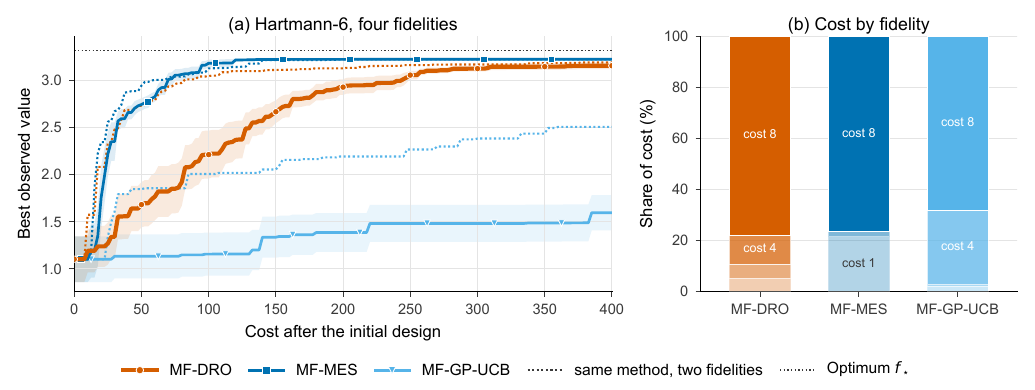}
\caption{Hartmann-6 with four fidelities, costs $1{:}2{:}4{:}8$.
(a) Best observed value against cost, each
with four fidelities (solid) and with two (dotted). (b) Share of the cost
spent at each fidelity.}
\label{fig:k4}
\end{figure}

\paragraph{More fidelities.}
On Hartmann-6 with four fidelities (Figure~\ref{fig:k4}), where MF-MES and
MF-GP-UCB are also given all four, \method\ ends far ahead of MF-GP-UCB and
is not separable from MF-MES at cost 400.
It catches up slowly: it trails its own two-fidelity run until late in the
budget. A likely cause is the cost spent at the two middle fidelities. MF-MES ignores them and behaves as with two fidelities.
\method\ spreads its cheap queries over three fidelities
(Figure~\ref{fig:k4}b), so the same budget buys fewer queries, 83 on average
against 126 with two fidelities.

\begin{figure}
\centering
\includegraphics[width=0.62\textwidth]{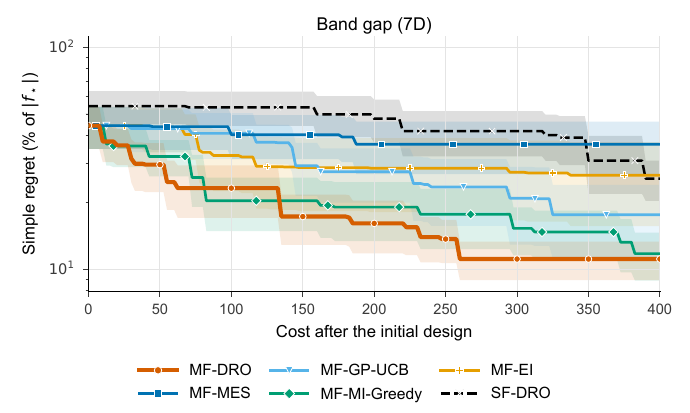}
\caption{The band-gap pool. Mean over ten seeds, band of one standard error.}
\label{fig:bandgap}
\end{figure}

\paragraph{Band gap.}
On the band-gap pool (Figure~\ref{fig:bandgap}), \method\ ends at a regret of
$11.1\%$, level with MF-MI-Greedy ($11.7\%$) and below MF-GP-UCB ($17.6\%$),
SF-\dro\ ($25.6\%$), MF-EI ($26.5\%$) and MF-MES ($36.5\%$).

\subsection{Discussion}
\label{sec:discussion}

\begin{figure}
\centering
\includegraphics[width=\textwidth]{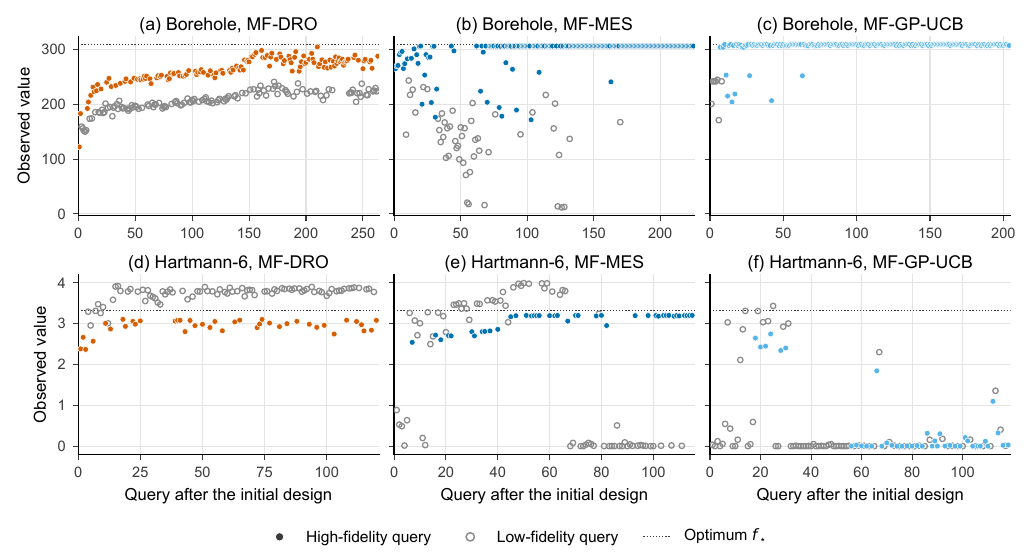}
\caption{Every real query of one run after the initial design, on Borehole
(top) and Hartmann-6 (bottom): the observed value against the index of the
query, by fidelity.}
\label{fig:spend}
\end{figure}

\paragraph{Budget spending.}
Figure~\ref{fig:spend} shows where one run of \method, MF-MES and MF-GP-UCB
places its queries; the patterns hold on all ten seeds. \method\ alternates between both
fidelities through the run. The
share of low-fidelity queries is larger
on Hartmann-6, where the high fidelity is more expensive. The policy probes
its current best region at the low fidelity, confirms it at
the high fidelity, and moves the region as the surrogate improves. The
baselines allocate the fidelities differently. MF-MES explores with the
low fidelity, with values spread over the whole range of the function, and
exploits with the high fidelity at its best point; on Borehole it stops using
the low fidelity once that point is found. MF-GP-UCB commits to the high
fidelity at once on Borehole, where it reaches the optimum at a vertex of the
domain, and on Hartmann-6 spends most of its queries, at both fidelities, in
regions of low value. The fidelity choice of \method\ follows no fixed rule:
the fidelity head is trained in every loop on the fidelities its teachers
choose under the current surrogate, so the mix adapts to the cost ratio and to
the surrogate's knowledge.

\begin{figure}[t]
\centering
\includegraphics[width=0.9\textwidth]{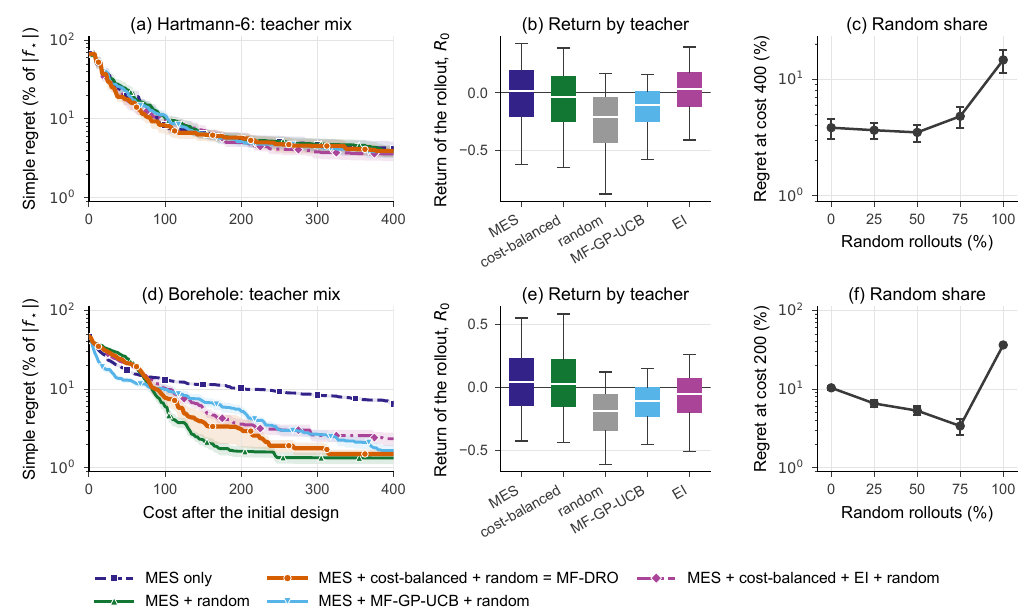}
\caption{Teachers. (a, d) Regret of \method\ trained on different teacher
mixes. (b, e) Return $R_0$ of the simulated rollouts of each teacher. (c, f) Regret against the share
of random rollouts in MES + random rollouts.}
\label{fig:teacher}
\end{figure}

\paragraph{Teacher mix and the return.}
\label{sec:mechanism}
Adding random rollouts to the rollouts of the MES teacher lowers the regret on
Borehole by a wide margin, on every seed, and leaves Hartmann-6 unchanged
(Figure~\ref{fig:teacher}a,d). A random rollout
learns less about $f_\star$ than a MES rollout, so its return is lower
(Figure~\ref{fig:teacher}b,e), and within one loop a MES rollout usually has
the higher return of the two. The transformer therefore receives both informative
and uninformative behavior with returns that separate them, and the target
$\Rtar$, the largest return in the buffer, almost always comes from the MES teacher.

Adding more informed teachers does not lower the regret. With the cost-balanced
teacher, with a high-fidelity expected-improvement (EI) teacher or with
MF-GP-UCB as a teacher, the regret is not separable from that of the
two-teacher mix on either benchmark. The return measures the information
gained about $f_\star$, which is the criterion the MES teacher maximizes. A
teacher that follows another criterion receives lower returns even when it
optimizes well on its own. MF-GP-UCB reaches the optimum on Borehole as a
baseline, yet as a teacher its rollouts receive returns well below those of
MES rollouts and are almost never the best of a loop; the returns of EI
rollouts lie between the two. The policy therefore does not replicate the locations proposed by the extra teachers.

The share of random rollouts matters at the extreme
(Figure~\ref{fig:teacher}c,f): when every rollout is random, no informed rollout is left for the target to select, and the regret rises sharply.

\begin{figure}
\centering
\includegraphics[width=\textwidth]{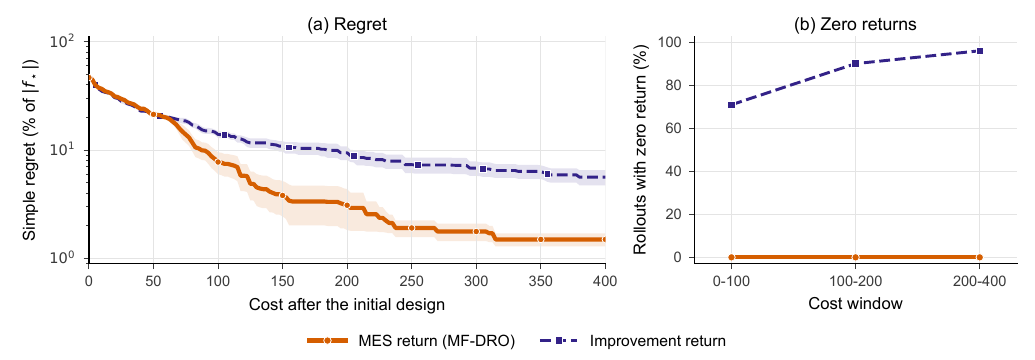}
\caption{Return labels on Borehole. (a) Regret of \method\ with the
MES return and with the improvement return of \dro. (b) Share of simulated
rollouts whose return $R_0$ is exactly zero.}
\label{fig:label}
\end{figure}

\paragraph{Return-to-go label.}
Besides the MES return of Eq.~\eqref{eq:rtg}, we try the
improvement return of the original \dro\ as the return-to-go label of the rollouts: the increase of the best high-fidelity value along
the rollout. On Borehole the MES return gives the lower
regret (Figure~\ref{fig:label}a). 

The MES return has four advantages:
\emph{1.~Dense.} Every observation changes the posterior of $f_\star$. Under the
improvement return, almost all rollouts have zero returns later in the run (Figure~\ref{fig:label}b), since the best value rarely improves once the surrogate has concentrated near the optimum.
\emph{2.~Non-myopic.} The MES return reflects the joint information that the query and all following queries provide, so a query that makes later ones more informative receives credit. This aligns with optimizing the final best value rather than a per-step reward.
\emph{3.~Comparable across fidelities.} The improvement return gives a
low-fidelity query zero by construction, because the best value is defined at
the highest fidelity. The MES return measures every fidelity in the same
unit, information about $f_\star$.
\emph{4.~Consistent with the teacher.} The label and the MES teacher measure the
same quantity, so the rollouts with the largest returns are those of the
informed teachers, which lets a high target select them.

\begin{figure}
\centering
\includegraphics[width=\textwidth]{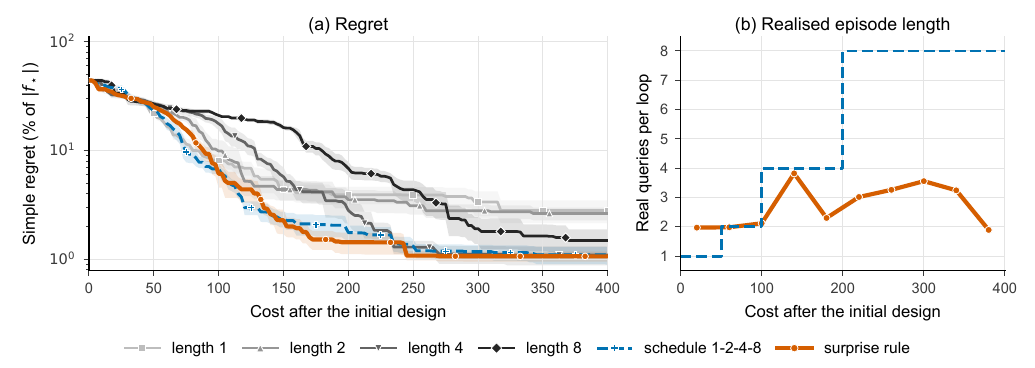}
\caption{Episode length on Borehole, with MES and random teachers.
(a) Regret for a fixed number of real queries per loop, for a schedule that
doubles the length at costs 50, 100 and 200, and for the surprise rule of
Section~\ref{sec:update}. (b) Real queries per loop.}
\label{fig:episode}
\end{figure}

\paragraph{Episode length.}
Figure~\ref{fig:episode} varies the number of real queries made per loop.
\emph{One query per loop}, the scheme of the original \dro, leads to the highest final regret. It uses a policy trained on eight-step rollouts for its first step only, and the first action alone is weakly predictive of the return: in a linear regression
of the return $R_0$ on the first action $(x_0,\ell_0)$ over the 40 rollouts of an ensemble
member (10 regressors: the 8 location coordinates, the fidelity, and an intercept; Borehole seed~42, cost~40),
the mean adjusted $R^2$ across the three members is 0.23; per teacher it is 0.09 for MES and 0.17 for Random. The policy acts myopically on a non-myopic label; this mismatch wastes the multi-step predictions of the surrogates.
\emph{Eight queries per loop} stalls early: it has the highest regret of all
rules early in the run and closes the gap later. Early in the run, each
episode commits eight queries to a surrogate built from little real data, so the surrogate and the policy are refitted at one-eighth the rate. The imprecise surrogate leads to suboptimal queries.

To address the two problems above, we use a surprise rule that adapts the length to the reliability of the surrogate. When
the real observations fall within the predicted range, the simulated rollouts
describe the real problem well and the policy may follow its plan for longer;
a surprising observation ends the episode and halves the next one. The episode length stays
short (around 2--4 queries per loop) throughout the run (Figure~\ref{fig:episode}b), because surprises remain frequent and prevent sustained growth. The surprise rule has the lowest regret among all rules early in the run, and matches the best fixed length run by the end (Figure~\ref{fig:episode}a).

\section{Conclusion}
\label{sec:conclusion}

\method\ extends Direct Regret Optimization to multi-fidelity Bayesian
optimization: it simulates trajectories that switch between fidelities on an
ensemble of Kennedy--O'Hagan Gaussian processes, and trains a decision
transformer with a fidelity head to choose both the location and the fidelity
of the next query. In addition to the multi-fidelity surrogate, \method\ adds three
components to \dro: a mix of teachers, an MES return, and multi-query
episodes. Teachers of different strength, from a max-value entropy acquisition
to a uniformly random rule, generate the trajectories; the MES return
labels each trajectory by the information it gains about the optimum, in the
same unit at every fidelity; and the policy makes several real
queries per loop, more when the surrogate predicts the real observations well
and fewer when it does not. All training data are simulated, so every real
evaluation is spent on optimization. Across synthetic problems of 2 to 10
dimensions and a real materials screen, \method\ is among the best methods on
every benchmark.

\section*{Acknowledgments}

The authors acknowledge the support of the National Science Foundation (NSF)
under grants 2037026, 2313131, 2332475, and 2543755, and of the Institute for
Climate and Sustainable Growth at the University of Chicago through a Seed Fund
award.

\bibliographystyle{plainnat}
\bibliography{refs}

@inproceedings{brandfonbrener2022rcsl,
  title     = {When Does Return-Conditioned Supervised Learning Work for Offline Reinforcement Learning?},
  author    = {David Brandfonbrener and Alberto Bietti and Jacob Buckman and Romain Laroche and Joan Bruna},
  booktitle = {Advances in Neural Information Processing Systems},
  volume    = {35},
  pages     = {1542--1553},
  year      = {2022}
}

@inproceedings{yang2022doc,
  title     = {Dichotomy of Control: Separating What You Can Control from What You Cannot},
  author    = {Mengjiao Yang and Dale Schuurmans and Pieter Abbeel and Ofir Nachum},
  booktitle = {The Eleventh International Conference on Learning Representations},
  year      = {2023},
  url       = {https://openreview.net/forum?id=qIfPbGBL4g}
}

@article{tanaka2024radt,
  title   = {Return-Aligned Decision Transformer},
  author  = {Tsunehiko Tanaka and Kenshi Abe and Kaito Ariu and Tetsuro Morimura and Edgar Simo-Serra},
  journal = {Transactions on Machine Learning Research},
  issn    = {2835-8856},
  year    = {2025},
  url     = {https://openreview.net/forum?id=lTt2cTW8h1}
}

@inproceedings{takeno2020mfmes,
  title     = {Multi-fidelity {B}ayesian Optimization with Max-value Entropy Search and its Parallelization},
  author    = {Shion Takeno and Hitoshi Fukuoka and Yuhki Tsukada and Toshiyuki Koyama and Motoki Shiga and Ichiro Takeuchi and Masayuki Karasuyama},
  booktitle = {Proceedings of the 37th International Conference on Machine Learning},
  pages     = {9334--9345},
  year      = {2020},
  volume    = {119},
  series    = {Proceedings of Machine Learning Research},
  publisher = {PMLR}
}

@inproceedings{chen2021dt,
  title     = {Decision Transformer: Reinforcement Learning via Sequence Modeling},
  author    = {Lili Chen and Kevin Lu and Aravind Rajeswaran and Kimin Lee and Aditya Grover and Michael Laskin and Pieter Abbeel and Aravind Srinivas and Igor Mordatch},
  booktitle = {Advances in Neural Information Processing Systems},
  volume    = {34},
  pages     = {15084--15097},
  year      = {2021}
}

@article{Kennedy_2000, title={Predicting the output from a complex computer code when fast approximations are available}, volume={87}, ISSN={1464-3510}, url={http://dx.doi.org/10.1093/biomet/87.1.1}, DOI={10.1093/biomet/87.1.1}, number={1}, journal={Biometrika}, publisher={Oxford University Press (OUP)}, author={Kennedy, M. C. and O'Hagan, A.}, year={2000}, month=Mar, pages={1–13} }

@article{zhang2025dro,
  title={Direct Regret Optimization in Bayesian Optimization},
  author={Fengxue Zhang and Yuxin Chen},
  journal={arXiv preprint arXiv:2507.06529},
  year={2025},
  eprint={2507.06529},
  archivePrefix={arXiv},
  url={https://arxiv.org/abs/2507.06529}
}

@inproceedings{wang2017mes,
  title     = {Max-value Entropy Search for Efficient {B}ayesian Optimization},
  author    = {Zi Wang and Stefanie Jegelka},
  booktitle = {Proceedings of the 34th International Conference on Machine Learning},
  pages     = {3627--3635},
  year      = {2017},
  volume    = {70},
  series    = {Proceedings of Machine Learning Research},
  publisher = {PMLR}
}

@inproceedings{wu2019mfkg,
  title     = {Practical Multi-fidelity {B}ayesian Optimization for Hyperparameter Tuning},
  author    = {Wu, Jian and Toscano-Palmerin, Saul and Frazier, Peter I. and Wilson, Andrew Gordon},
  booktitle = {Proceedings of The 35th Uncertainty in Artificial Intelligence Conference},
  pages     = {788--798},
  year      = {2020},
  volume    = {115},
  series    = {Proceedings of Machine Learning Research},
  publisher = {PMLR}
}

@article{kandasamy2016mfgpucb,
  title     = {Multi-fidelity Gaussian Process Bandit Optimisation},
  author    = {Kirthevasan Kandasamy and Gautam Dasarathy and Junier B. Oliva and Jeff Schneider and Barnabas Poczos},
  journal   = {Journal of Artificial Intelligence Research},
  volume    = {66},
  pages     = {151--196},
  year      = {2019},
  DOI       = {10.1613/jair.1.11288}
}

@inproceedings{kandasamy2017boca,
  title     = {Multi-fidelity {B}ayesian Optimisation with Continuous Approximations},
  author    = {Kirthevasan Kandasamy and Gautam Dasarathy and Jeff Schneider and Barnab{\'a}s P{\'o}czos},
  booktitle = {Proceedings of the 34th International Conference on Machine Learning},
  pages     = {1799--1808},
  year      = {2017},
  volume    = {70},
  series    = {Proceedings of Machine Learning Research},
  publisher = {PMLR}
}

@inproceedings{poloczek2017misokg,
  title     = {Multi-Information Source Optimization},
  author    = {Matthias Poloczek and Jialei Wang and Peter I. Frazier},
  booktitle = {Advances in Neural Information Processing Systems},
  volume    = {30},
  year      = {2017}
}

@inproceedings{song2019mfmigreedy,
  title     = {A General Framework for Multi-fidelity {B}ayesian Optimization with {G}aussian Processes},
  author    = {Jialin Song and Yuxin Chen and Yisong Yue},
  booktitle = {Proceedings of the 22nd International Conference on Artificial Intelligence and Statistics},
  pages     = {3158--3167},
  year      = {2019},
  volume    = {89},
  series    = {Proceedings of Machine Learning Research},
  publisher = {PMLR}
}

@article{moss2021gibbon,
  title   = {{GIBBON}: General-purpose Information-Based {B}ayesian OptimisatioN},
  author  = {Henry B. Moss and David S. Leslie and Javier Gonz{\'a}lez and Paul Rayson},
  journal = {Journal of Machine Learning Research},
  year    = {2021},
  volume  = {22},
  number  = {235},
  pages   = {1--49},
  url     = {http://jmlr.org/papers/v22/21-0120.html}
}

@inproceedings{chen2022optformer,
  title     = {Towards Learning Universal Hyperparameter Optimizers with Transformers},
  author    = {Yutian Chen and Xingyou Song and Chansoo Lee and Zi Wang and Qiuyi Zhang and David Dohan and Kazuya Kawakami and Greg Kochanski and Arnaud Doucet and Marc'aurelio Ranzato and Sagi Perel and Nando de Freitas},
  booktitle = {Advances in Neural Information Processing Systems},
  volume    = {35},
  pages     = {32053--32068},
  year      = {2022}
}

@inproceedings{maraval2023nap,
  title     = {End-to-End Meta-{B}ayesian Optimisation with Transformer Neural Processes},
  author    = {Alexandre Maraval and Matthieu Zimmer and Antoine Grosnit and Haitham Bou Ammar},
  booktitle = {Advances in Neural Information Processing Systems},
  volume    = {36},
  pages     = {11246--11260},
  year      = {2023}
}

@inproceedings{muller2023pfns4bo,
  title     = {{PFN}s4{BO}: In-Context Learning for {B}ayesian Optimization},
  author    = {M\"{u}ller, Samuel and Feurer, Matthias and Hollmann, Noah and Hutter, Frank},
  booktitle = {Proceedings of the 40th International Conference on Machine Learning},
  pages     = {25444--25470},
  year      = {2023},
  volume    = {202},
  series    = {Proceedings of Machine Learning Research},
  publisher = {PMLR}
}

@inproceedings{cheon2024earlbo,
  title     = {{EARL}-{BO}: Reinforcement Learning for Multi-Step Lookahead, High-Dimensional {B}ayesian Optimization},
  author    = {Cheon, Mujin and Lee, Jay H and Koh, Dong-Yeun and Tsay, Calvin},
  booktitle = {Proceedings of the 42nd International Conference on Machine Learning},
  pages     = {10182--10198},
  year      = {2025},
  volume    = {267},
  series    = {Proceedings of Machine Learning Research},
  publisher = {PMLR}
}

@inproceedings{hung2025boformer,
  title     = {{BOFormer}: Learning to Solve Multi-Objective {B}ayesian Optimization via Non-{M}arkovian {RL}},
  author    = {Hung, Yu Heng and Lin, Kai-Jie and Lin, Yu-Heng and Wang, Chien-Yi and Sun, Cheng and Hsieh, Ping-Chun},
  booktitle = {International Conference on Learning Representations},
  pages     = {88925--88952},
  volume    = {2025},
  year      = {2025},
  url       = {https://proceedings.iclr.cc/paper_files/paper/2025/file/dd10067ae600846d3cac9982064a128c-Paper-Conference.pdf}
}

@inproceedings{paster2022esper,
  title     = {You Can't Count on Luck: Why Decision Transformers and RvS Fail in Stochastic Environments},
  author    = {Keiran Paster and Sheila McIlraith and Jimmy Ba},
  booktitle = {Advances in Neural Information Processing Systems},
  volume    = {35},
  pages     = {38966--38979},
  year      = {2022}
}

@article{wang2024cgdt, title={Critic-Guided Decision Transformer for Offline Reinforcement Learning}, volume={38}, ISSN={2159-5399}, url={http://dx.doi.org/10.1609/aaai.v38i14.29499}, DOI={10.1609/aaai.v38i14.29499}, number={14}, journal={Proceedings of the AAAI Conference on Artificial Intelligence}, publisher={Association for the Advancement of Artificial Intelligence (AAAI)}, author={Wang, Yuanfu and Yang, Chao and Wen, Ying and Liu, Yu and Qiao, Yu}, year={2024}, month=Mar, pages={15706–15714} }

@article{huang2006mfei, title={Sequential kriging optimization using multiple-fidelity evaluations}, volume={32}, ISSN={1615-1488}, url={http://dx.doi.org/10.1007/s00158-005-0587-0}, DOI={10.1007/s00158-005-0587-0}, number={5}, journal={Structural and Multidisciplinary Optimization}, publisher={Springer Science and Business Media LLC}, author={Huang, D. and Allen, T. T. and Notz, W. I. and Miller, R. A.}, year={2006}, month=May, pages={369–382} }

@article{xiong2013mf, title={Sequential Design and Analysis of High-Accuracy and Low-Accuracy Computer Codes}, volume={55}, ISSN={1537-2723}, url={http://dx.doi.org/10.1080/00401706.2012.723572}, DOI={10.1080/00401706.2012.723572}, number={1}, journal={Technometrics}, publisher={Informa UK Limited}, author={Xiong, Shifeng and Qian, Peter Z. G. and Wu, C. F. Jeff}, year={2012}, month=Aug, pages={37–46} }

@article{vanrijn2020mf2, title={MF2: A Collection of Multi-Fidelity Benchmark Functions in Python}, volume={5}, ISSN={2475-9066}, url={http://dx.doi.org/10.21105/joss.02049}, DOI={10.21105/joss.02049}, number={52}, journal={Journal of Open Source Software}, publisher={The Open Journal}, author={van Rijn, Sander and Schmitt, Sebastian}, year={2020}, month=Aug, pages={2049} }

@article{ackleymf2020,
  title={Information-Theoretic Multi-Objective Bayesian Optimization with Continuous Approximations},
  author={Syrine Belakaria and Aryan Deshwal and Janardhan Rao Doppa},
  journal={arXiv preprint arXiv:2009.05700},
  year={2020},
  eprint={2009.05700},
  archivePrefix={arXiv}
}

@article{ackleymf2024,
  title     = {Best Practices for Multi-Fidelity {B}ayesian Optimization in Materials and Molecular Research},
  author    = {V{\'\i}ctor Sabanza-Gil and Riccardo Barbano and Daniel Pacheco Guti{\'e}rrez and Jeremy S. Luterbacher and Jos{\'e} Miguel Hern{\'a}ndez-Lobato and Philippe Schwaller and Lo{\"\i}c Roch},
  journal   = {Nature Computational Science},
  volume    = {5},
  number    = {7},
  pages     = {572--581},
  year      = {2025},
  DOI       = {10.1038/s43588-025-00822-9}
}

@article{difiore2024nm2bo, title={NM2-BO: Non-Myopic Multifidelity Bayesian Optimization}, volume={299}, ISSN={0950-7051}, url={http://dx.doi.org/10.1016/j.knosys.2024.111959}, DOI={10.1016/j.knosys.2024.111959}, journal={Knowledge-Based Systems}, publisher={Elsevier BV}, author={Di Fiore, Francesco and Mainini, Laura}, year={2024}, month=sep, pages={111959} }

@article{do2025mfboreview, title={Multifidelity Bayesian Optimization: A Review}, volume={63}, ISSN={1533-385X}, url={http://dx.doi.org/10.2514/1.J063812}, DOI={10.2514/1.j063812}, number={6}, journal={AIAA Journal}, publisher={American Institute of Aeronautics and Astronautics (AIAA)}, author={Do, Bach and Zhang, Ruda}, year={2025}, month=jun, pages={2286–2322} }

@article{golub1969gauss, title={Calculation of Gauss quadrature rules}, volume={23}, ISSN={0025-5718}, url={http://dx.doi.org/10.1090/S0025-5718-69-99647-1}, DOI={10.1090/s0025-5718-69-99647-1}, number={106}, journal={Mathematics of Computation}, publisher={American Mathematical Society (AMS)}, author={Golub, Gene H. and Welsch, John H.}, year={1969}, pages={221–230} }

@article{McKay_1979, title={Comparison of Three Methods for Selecting Values of Input Variables in the Analysis of Output from a Computer Code}, volume={21}, ISSN={1537-2723}, url={http://dx.doi.org/10.1080/00401706.1979.10489755}, DOI={10.1080/00401706.1979.10489755}, number={2}, journal={Technometrics}, publisher={Informa UK Limited}, author={McKay, M. D. and Beckman, R. J. and Conover, W. J.}, year={1979}, month=May, pages={239–245} }

@article{Le_Gratiet_2014, title={RECURSIVE CO-KRIGING MODEL FOR DESIGN OF COMPUTER EXPERIMENTS WITH MULTIPLE LEVELS OF FIDELITY}, volume={4}, ISSN={2152-5080}, url={http://dx.doi.org/10.1615/Int.J.UncertaintyQuantification.2014006914}, DOI={10.1615/int.j.uncertaintyquantification.2014006914}, number={5}, journal={International Journal for Uncertainty Quantification}, publisher={Begell House}, author={Le Gratiet, Loic and Garnier, Josselin}, year={2014}, pages={365–386} }

@article{chen2021mfdata, title={Learning properties of ordered and disordered materials from multi-fidelity data}, volume={1}, ISSN={2662-8457}, url={http://dx.doi.org/10.1038/s43588-020-00002-x}, DOI={10.1038/s43588-020-00002-x}, number={1}, journal={Nature Computational Science}, publisher={Springer Science and Business Media LLC}, author={Chen, Chi and Zuo, Yunxing and Ye, Weike and Li, Xiangguo and Ong, Shyue Ping}, year={2021}, month=Jan, pages={46–53} }

@inproceedings{jiang2020nonmyopic,
  title     = {Efficient Nonmyopic {B}ayesian Optimization via One-Shot Multi-Step Trees},
  author    = {Jiang, Shali and Jiang, Daniel and Balandat, Maximilian and Karrer, Brian and Gardner, Jacob and Garnett, Roman},
  booktitle = {Advances in Neural Information Processing Systems},
  pages     = {18039--18049},
  volume    = {33},
  year      = {2020}
}

@inproceedings{gonzalez2015glasses,
  title     = {{GLASSES}: Relieving The Myopia Of {B}ayesian Optimisation},
  author    = {Gonz{\'a}lez, Javier and Osborne, Michael and Lawrence, Neil},
  booktitle = {Proceedings of the 19th International Conference on Artificial Intelligence and Statistics},
  pages     = {790--799},
  year      = {2016},
  volume    = {51},
  series    = {Proceedings of Machine Learning Research},
  publisher = {PMLR}
}

\clearpage
\appendix

\section{Table of notations}
\label{app:notation}

{\footnotesize
\setlength{\tabcolsep}{6pt}
\begin{longtable}{@{}p{0.19\textwidth}p{0.77\textwidth}@{}}
\toprule
\textbf{Notation} & \textbf{Meaning}\\
\midrule
\endfirsthead
\toprule
\textbf{Notation} & \textbf{Meaning}\\
\midrule
\endhead
\bottomrule
\endlastfoot
\multicolumn{2}{c}{\textbf{Problem Formulation} (Section~\ref{sec:problem})}\\[2pt]
$\mathcal{X}$, $d$ & input domain, $\mathcal{X}\subset\mathbb{R}^d$, and its dimension\\
$\xs$ & a location (design), $\xs\in\mathcal{X}$\\
$M$ & number of fidelities\\
$\ell$ & fidelity index, $\ell\in\{1,\dots,M\}$, ordered by increasing accuracy and cost\\
$f_\ell$, $f$ & function at fidelity $\ell$; the objective is the highest fidelity, $f=f_M$\\
$(\xs,\ell)$, $y$ & a query, a location with a fidelity; its observation, $y=f_\ell(\xs)$\\
$c_\ell$ & cost of a query at fidelity $\ell$, $c_1<\dots<c_M$\\
$\mathcal{D}_0$, $n_\ell$ & initial design; number of its evaluations at fidelity $\ell$\\
$t$ & index of a real query after the initial design\\
$\pi$ & query policy, $(\xs_t,\ell_t)=\pi(\mathcal{D}_{t-1})$\\
$\xs_t$, $\ell_t$, $y_t$ & location, fidelity and observation of real query $t$\\
$\mathcal{D}_t$ & real data after $t$ queries, $\mathcal{D}_t=\mathcal{D}_{t-1}\cup\{(\xs_t,\ell_t,y_t)\}$\\
$C_t$ & cost spent after the initial design, $C_t=\sum_{s=1}^{t}c_{\ell_s}$\\
$B$ & cost budget after the initial design\\
$T_B$ & last query that fits in the budget, $T_B=\max\{t:\,C_t\le B\}$\\
$\xs_\star$, $f_\star$ & maximizer of $f_M$ and the optimal value, $f_\star=f_M(\xs_\star)$\\
$r_t$ & simple regret after $t$ queries: $f_\star$ minus the best value observed at fidelity $M$\\[3pt]
\midrule
\multicolumn{2}{c}{\textbf{Algorithm} (Algorithm~\ref{alg:mfdro})}\\[2pt]
$J$, $\GP_j$ & size of the surrogate ensemble; its $j$-th member\\
$K$ & number of rollouts simulated on each ensemble member in one loop\\
$L$ & rollout length, the number of simulated queries in a rollout\\
$\tau$ & step index within a rollout, $\tau=0,\dots,L-1$\\
$\mathcal{T}_{j,k}$ & the $k$-th rollout simulated on $\GP_j$\\
$\st_\tau$, $\st_t$ & state at step $\tau$ of a rollout; state of the real data before query $t$\\
$\at_\tau$ & action at step $\tau$, a location and a fidelity, $\at_\tau=(\xs_\tau,\ell_\tau)$\\
$R_\tau$ & return-to-go at step $\tau$\\
$B_\tau$ & budget-to-go at step $\tau$\\
$\Bsim$ & simulation buffer: the $JK$ rollouts of the current loop\\
$\roi_{j,t}$ & region of interest of $\GP_j$ at query $t$\\
$\mathrm{UCB}_{j,t}$, $\mathrm{LCB}_{j,t}$ & upper and lower confidence bounds of $f_M$ under $\GP_j$, $\mu_M\pm\beta_t^{1/2}\sigma_M$\\
$\Rtar$, $\Btar$ & target return-to-go and target budget-to-go given to the transformer at inference\\
$E$, $e$ & episode length, the largest number of real queries in one loop; position within an episode, $e=0,\dots,E-1$\\
$\mu_\ell(\xs)$, $\sigma_\ell(\xs)$ & posterior mean and standard deviation of $f_\ell(\xs)$ under the surrogate\\
$\zeta$ & surprise of a real observation, $\zeta=\lvert y_t-\mu_{\ell_t}(\xs_t)\rvert/\sigma_{\ell_t}(\xs_t)$\\
$\kappa$ & surprise threshold: the episode ends when $\zeta>\kappa$\\[3pt]
\midrule
\multicolumn{2}{c}{\textbf{Method} (Section~\ref{sec:method})}\\[2pt]
$\delta_\ell$ & discrepancy of fidelity $\ell$: the part of $f_\ell$ that the fidelity below does not explain\\
$\rho_{\ell-1}$ & coupling coefficient between fidelities $\ell-1$ and $\ell$, $f_\ell=\rho_{\ell-1}f_{\ell-1}+\delta_\ell$\\
$\eta_\ell$, $k_\ell$ & constant mean and kernel of the Gaussian process $\delta_\ell$\\
$\epsilon$, $\sigma_{n,\ell}^2$ & observation noise; its variance at fidelity $\ell$\\
$\theta$ & hyperparameters of a surrogate: couplings, means, kernel parameters and noise variances\\
$X_\ell$, $\mathbf{y}_\ell$ & locations and observations of fidelity $\ell$ in the data\\
$\mathbf{K}_\ell$ & kernel matrix of fidelity $\ell$, $k_\ell(X_\ell,X_\ell)+\sigma_{n,\ell}^2\mathbf{I}$\\
$\mathbf{r}_\ell$ & residuals of fidelity $\ell$, $\mathbf{y}_\ell-\rho_{\ell-1}\mu_{\ell-1}(X_\ell)$, with $\mathbf{r}_1=\mathbf{y}_1$\\
$m_\ell$, $v_\ell$ & posterior mean and covariance of $\delta_\ell$\\
$\lambda_\ell$ & change of $f_M$ per unit change of $f_\ell$, $\lambda_\ell=\rho_\ell\rho_{\ell+1}\cdots\rho_{M-1}$, $\lambda_M=1$\\
$\sigma_{M\mid\ell}^2(\xs)$ & variance of $f_M(\xs)$ that remains once $f_\ell(\xs)$ is known\\
$s_\ell^2(\xs)$ & predictive variance of $f_\ell(\xs)$ including observation noise, used to draw simulated observations\\
$\mathcal{D}^{(\tau)}$, $y_\tau$ & data of a rollout before step $\tau$, the real data and $\tau$ simulated observations; the simulated observation of step $\tau$\\
$\mathcal{C}$ & candidate pool of a rollout, drawn from the region of interest\\
$\beta_t$, $q$ & confidence parameter of the region of interest; fraction of uniform draws it admits\\
$\alpha_\ell(\xs;\mathcal{D})$ & information that an observation of fidelity $\ell$ at $\xs$ gives about $f_\star$\\
$I(\cdot\,;\cdot)$, $H[\cdot]$ & mutual information; differential entropy\\
$z$, $\gamma_z$ & a value of the optimal value $f_\star$; its standardized distance from the posterior mean, $\gamma_z=(z-\mu_M)/\sigma_M$\\
$\phi$, $\Phi$ & standard normal density and distribution function\\
$u$, $q_z(u)$ & a value of the observation; density of the observation given $f_\star=z$\\
$L_{\mathrm{low}}$, $L_{\mathrm{high}}$ & numbers of steps of the low- and the high-fidelity phase of a rollout of the cost-balanced teacher\\
$\mathcal{G}(a,b)$ & Gumbel distribution with location $a$ and scale $b$\\
$b_\tau$, $b_L$, $b_e$ & Gumbel scale fitted to the posterior of $f_\star$ before step $\tau$; after the last step of a rollout; after the first $e$ real observations of an episode\\
$\eul$ & Euler--Mascheroni constant\\
$R_0^{(i)}$, $\btg_0^{(i)}$ & return-to-go and budget-to-go at step 0 of rollout $i$ in $\Bsim$\\
$\bar R$ & largest value of $\max_iR_0^{(i)}$ over all loops so far\\
$\Rtar^{(e)}$, $\Btar^{(e)}$ & targets at position $e$ of an episode, reduced by the return gained and the cost spent in the episode\\
\end{longtable}
}

\section{Per-seed results}
\label{app:perseed}
Table~\ref{tab:perseed} gives the simple regret of every run at cost 400, as a
percentage of $\lvert f_\star\rvert$ (absolute on Ackley), for each seed, with
the mean and its standard error over the ten seeds. On Hartmann-6 with four
fidelities all three methods use four.

\begin{table}[p]
\centering
\caption{Simple regret at cost 400 for every seed (columns 42 to 51),
\% of $\lvert f_\star\rvert$ (absolute on Ackley), with the mean $\pm$
standard error. Lowest mean per benchmark in bold.}
\label{tab:perseed}
\setlength{\tabcolsep}{3pt}
\scriptsize
\begin{tabular}{lrrrrrrrrrrc}
\toprule
Method & 42 & 43 & 44 & 45 & 46 & 47 & 48 & 49 & 50 & 51 & Mean $\pm$ s.e. \\
\midrule
\multicolumn{12}{c}{\textbf{Currin}} \\[1pt]
\method & 0.000 & 0.000 & 0.000 & 0.000 & 0.000 & 0.000 & 0.001 & 0.001 & 0.010 & 0.000 & $0.001 \pm 0.001$ \\
MF-MES & 0.000 & 0.000 & 0.000 & 0.000 & 0.000 & 0.000 & 0.000 & 0.002 & 0.000 & 0.000 & $0.000 \pm 0.000$ \\
MF-GP-UCB & 0.000 & 0.000 & 0.003 & 0.000 & 0.004 & 0.000 & 0.000 & 0.000 & 0.016 & 0.000 & $0.002 \pm 0.002$ \\
MF-MI-Greedy & 0.000 & 0.000 & 0.000 & 0.000 & 0.000 & 0.000 & 0.000 & 0.000 & 0.000 & 0.000 & $\mathbf{0.000 \pm 0.000}$ \\
MF-EI & 0.000 & 0.015 & 0.089 & 0.008 & 0.000 & 0.000 & 0.118 & 0.001 & 0.024 & 0.001 & $0.026 \pm 0.013$ \\
SF-\dro & 0.000 & 0.006 & 0.009 & 0.000 & 0.001 & 0.030 & 0.001 & 0.000 & 0.001 & 0.000 & $0.005 \pm 0.003$ \\
\midrule
\multicolumn{12}{c}{\textbf{Hartmann-6}} \\[1pt]
\method & 6.49 & 0.74 & 5.06 & 6.05 & 4.05 & 1.40 & 4.57 & 1.45 & 5.26 & 4.08 & $3.92 \pm 0.64$ \\
MF-MES & 3.61 & 3.64 & 3.60 & 3.63 & 3.60 & 0.03 & 3.60 & 0.00 & 3.62 & 3.63 & $\mathbf{2.90 \pm 0.48}$ \\
MF-GP-UCB & 17.28 & 25.44 & 22.67 & 74.62 & 22.25 & 21.55 & 10.29 & 7.98 & 26.22 & 16.70 & $24.50 \pm 5.89$ \\
MF-MI-Greedy & 22.03 & 60.51 & 22.67 & 54.94 & 17.82 & 65.17 & 44.55 & 42.73 & 51.91 & 19.00 & $40.13 \pm 5.78$ \\
MF-EI & 12.38 & 90.66 & 5.38 & 78.21 & 7.00 & 65.17 & 44.65 & 8.26 & 82.12 & 5.29 & $39.91 \pm 11.41$ \\
SF-\dro & 8.49 & 8.74 & 4.48 & 4.88 & 10.93 & 16.43 & 3.95 & 10.73 & 9.35 & 8.49 & $8.65 \pm 1.18$ \\
\midrule
\multicolumn{12}{c}{\textbf{Hartmann-6, four fidelities}} \\[1pt]
\method & 6.42 & 5.61 & 11.10 & 9.15 & 6.11 & 2.00 & 4.80 & 1.02 & 2.11 & 1.11 & $4.94 \pm 1.09$ \\
MF-MES & 3.62 & 3.64 & 3.63 & 3.62 & 3.62 & 0.02 & 3.62 & 3.62 & 3.64 & 0.03 & $\mathbf{2.91 \pm 0.48}$ \\
MF-GP-UCB & 41.65 & 76.44 & 22.67 & 73.68 & 68.56 & 64.47 & 44.65 & 42.73 & 47.23 & 37.29 & $51.94 \pm 5.62$ \\
\midrule
\multicolumn{12}{c}{\textbf{Borehole}} \\[1pt]
\method & 1.47 & 2.20 & 1.37 & 1.61 & 0.80 & 0.87 & 2.80 & 1.51 & 1.72 & 0.64 & $1.50 \pm 0.21$ \\
MF-MES & 0.97 & 0.93 & 1.25 & 1.24 & 1.23 & 2.08 & 1.40 & 1.19 & 1.61 & 1.83 & $1.37 \pm 0.12$ \\
MF-GP-UCB & 0.00 & 0.00 & 0.00 & 0.00 & 0.00 & 0.00 & 0.00 & 0.00 & 0.00 & 0.00 & $\mathbf{0.00 \pm 0.00}$ \\
MF-MI-Greedy & 13.74 & 22.32 & 25.41 & 30.76 & 28.85 & 31.57 & 13.88 & 22.96 & 21.80 & 12.40 & $22.37 \pm 2.24$ \\
MF-EI & 10.85 & 7.78 & 13.32 & 11.06 & 12.74 & 11.10 & 7.86 & 13.39 & 8.98 & 10.71 & $10.78 \pm 0.65$ \\
SF-\dro & 14.18 & 13.91 & 14.01 & 13.88 & 14.37 & 14.54 & 12.69 & 15.50 & 14.84 & 13.41 & $14.13 \pm 0.24$ \\
\midrule
\multicolumn{12}{c}{\textbf{Ackley}} \\[1pt]
\method & 2.60 & 1.64 & 2.15 & 1.84 & 1.88 & 1.91 & 2.33 & 1.98 & 2.44 & 2.81 & $\mathbf{2.16 \pm 0.12}$ \\
MF-MES & 5.48 & 4.77 & 3.94 & 6.91 & 7.63 & 4.86 & 4.05 & 4.97 & 4.10 & 3.75 & $5.05 \pm 0.41$ \\
MF-GP-UCB & 4.12 & 8.91 & 8.93 & 8.72 & 8.59 & 4.36 & 7.38 & 8.46 & 8.23 & 8.95 & $7.66 \pm 0.59$ \\
MF-MI-Greedy & 5.77 & 5.57 & 6.19 & 6.39 & 6.18 & 6.49 & 7.14 & 8.46 & 8.03 & 5.79 & $6.60 \pm 0.31$ \\
MF-EI & 4.50 & 5.16 & 5.06 & 4.75 & 4.62 & 4.63 & 4.19 & 5.02 & 4.67 & 5.18 & $4.78 \pm 0.10$ \\
SF-\dro & 3.07 & 3.36 & 3.14 & 2.49 & 2.80 & 2.89 & 2.82 & 3.57 & 3.14 & 2.68 & $3.00 \pm 0.10$ \\
\midrule
\multicolumn{12}{c}{\textbf{Band gap}} \\[1pt]
\method & 17.69 & 12.26 & 4.80 & 2.01 & 5.90 & 21.64 & 17.35 & 7.08 & 17.06 & 5.23 & $\mathbf{11.10 \pm 2.19}$ \\
MF-MES & 100.00 & 12.26 & 59.30 & 2.01 & 21.72 & 4.46 & 30.31 & 35.45 & 66.07 & 33.45 & $36.50 \pm 9.72$ \\
MF-GP-UCB & 63.87 & 12.26 & 29.41 & 2.01 & 3.78 & 16.07 & 4.46 & 3.78 & 3.40 & 36.83 & $17.59 \pm 6.40$ \\
MF-MI-Greedy & 8.69 & 12.26 & 32.41 & 2.01 & 12.21 & 3.78 & 6.56 & 16.07 & 18.70 & 4.76 & $11.75 \pm 2.86$ \\
MF-EI & 100.00 & 0.30 & 0.21 & 2.01 & 3.89 & 42.96 & 12.26 & 35.45 & 66.07 & 1.77 & $26.49 \pm 10.86$ \\
SF-\dro & 25.26 & 32.66 & 1.08 & 37.00 & 44.67 & 8.22 & 8.22 & 37.00 & 47.61 & 14.07 & $25.58 \pm 5.27$ \\
\bottomrule
\end{tabular}

\end{table}

\section{Proofs}
\label{app:proofs}

Throughout, $\phi$ and $\Phi$ are the standard normal density and distribution
function, $H[p]=-\int p\log p$ is the differential entropy, and all posterior
quantities are evaluated at a fixed location $\xs$, which we omit.

\subsection[Posterior of the recursive surrogate, Eqs.\ (7) and (9)]{Posterior of the recursive surrogate, Eqs.~\eqref{eq:posterior} and \eqref{eq:coupling}}

\paragraph{Discrepancies.} Under items 2--5 of Assumption~\ref{ass:ko},
$\delta_\ell$ is a Gaussian process with mean $\eta_\ell$ and kernel $k_\ell$
observed through $\mathbf{r}_\ell=\delta_\ell(X_\ell)+\boldsymbol{\epsilon}$
with noise variance $\sigma_{n,\ell}^2$: by Eq.~\eqref{eq:ko} an observation
of fidelity $\ell$ at $\xs$ is
$y=\rho_{\ell-1}f_{\ell-1}(\xs)+\delta_\ell(\xs)+\epsilon$, and item 5
replaces $f_{\ell-1}(\xs)$ by $\mu_{\ell-1}(\xs)$, which gives
Eq.~\eqref{eq:residual}. Gaussian-process conditioning of $\delta_\ell$ on
$\mathbf{r}_\ell$ is Eq.~\eqref{eq:delta-post}, and the discrepancies remain
independent given the data, because each is conditioned on its own residuals
only.

\paragraph{Recursion.} By Eq.~\eqref{eq:ko},
$f_\ell=\rho_{\ell-1}f_{\ell-1}+\delta_\ell$, and $f_{\ell-1}$ is a linear
combination of $\delta_1,\dots,\delta_{\ell-1}$, hence Gaussian and
independent of $\delta_\ell$. Therefore $f_\ell(\xs)$ is Gaussian with
$\mu_\ell=\rho_{\ell-1}\mu_{\ell-1}+m_\ell$ and
$\sigma_\ell^2=\rho_{\ell-1}^2\sigma_{\ell-1}^2+v_\ell$, which is
Eq.~\eqref{eq:posterior}.

\paragraph{Relation to the target.} Put
$\Delta_\ell=\sum_{i=\ell+1}^{M}\lambda_i\delta_i$. We show
$f_M=\lambda_\ell f_\ell+\Delta_\ell$ for $\ell=M,M-1,\dots,1$ by downward
induction. For $\ell=M$ it reads $f_M=f_M$, since $\lambda_M=1$ and $\Delta_M=0$.
If it holds for $\ell$, then by Eq.~\eqref{eq:ko}
$f_M=\lambda_\ell(\rho_{\ell-1}f_{\ell-1}+\delta_\ell)+\Delta_\ell
=\lambda_{\ell-1}f_{\ell-1}+\lambda_\ell\delta_\ell+\Delta_\ell
=\lambda_{\ell-1}f_{\ell-1}+\Delta_{\ell-1}$, because
$\lambda_{\ell-1}=\rho_{\ell-1}\lambda_\ell$. $\Delta_\ell$ is a combination of
$\delta_{\ell+1},\dots,\delta_M$ and $f_\ell$ one of
$\delta_1,\dots,\delta_\ell$, so the two are independent. Hence
$\mathrm{Cov}(f_\ell,f_M)=\lambda_\ell\sigma_\ell^2$,
$\sigma_M^2=\lambda_\ell^2\sigma_\ell^2+\sigma_{M\mid\ell}^2$ with
$\sigma_{M\mid\ell}^2=\mathrm{Var}(\Delta_\ell)=\sum_{i>\ell}\lambda_i^2v_i$, which is
Eq.~\eqref{eq:coupling}, and
\begin{equation*}
  f_M(\xs)\mid f_\ell(\xs)=u\ \sim\
  \mathcal{N}\bigl(\mu_M+\lambda_\ell(u-\mu_\ell),\ \sigma_{M\mid\ell}^2\bigr).
\end{equation*}
Taking $\ell=1$ gives $f_M=\sum_{i=1}^{M}\lambda_i\delta_i$, the form used for joint
draws of $f_M$.

\paragraph{Update.} Adding one observation $(\xs,y)$ of fidelity $\ell$ appends to
$\mathbf{K}_\ell$ the column $\mathbf{k}=k_\ell(X_\ell,\xs)$ and the diagonal
entry $c=k_\ell(\xs,\xs)+\sigma_{n,\ell}^2$. If
$\mathbf{K}_\ell=\mathbf{C}\mathbf{C}^{\top}$ with $\mathbf{C}$ lower
triangular, the factor of the augmented matrix is
\begin{equation*}
  \begin{pmatrix}\mathbf{C}&\mathbf{0}\\ \mathbf{l}^{\top}&d\end{pmatrix},
  \qquad \mathbf{l}=\mathbf{C}^{-1}\mathbf{k},\quad
  d=\sqrt{c-\mathbf{l}^{\top}\mathbf{l}},
\end{equation*}
one triangular solve. For $i>\ell$ only the right-hand side
$\mathbf{r}_i$ of Eq.~\eqref{eq:delta-post} changes. \hfill$\square$

\subsection{Proof of Proposition~\ref{prop:mfmes}}

Fix $\xs$ and let $u=f_\ell(\xs)$ and $w=f_M(\xs)$. By the previous
subsection, $u\sim\mathcal{N}(\mu_\ell,\sigma_\ell^2)$ and
$w\mid u\sim\mathcal{N}(\mu_M+\lambda_\ell(u-\mu_\ell),\sigma_{M\mid\ell}^2)$ given
$\mathcal{D}$. Under
Assumption~\ref{ass:trunc}, conditioning on $f_\star=z$ restricts the joint
distribution of $(u,w)$ to the event $\{w\le z\}$, whose probability is
$\Pr[w\le z]=\Phi(\gamma_z)$. By Bayes' rule,
\begin{equation*}
  q_z(u)=\frac{p(u)\,\Pr[w\le z\mid u]}{\Pr[w\le z]}
  =\frac{1}{\sigma_\ell}\phi\Bigl(\frac{u-\mu_\ell}{\sigma_\ell}\Bigr)
  \frac{\Phi\bigl((z-\mu_M-\lambda_\ell(u-\mu_\ell))/\sigma_{M\mid\ell}\bigr)}{\Phi(\gamma_z)},
\end{equation*}
which is Eq.~\eqref{eq:mfmes-density}. Since $y=u$,
$H[p(y\mid\mathcal{D})]=\log(\sqrt{2\pi e}\,\sigma_\ell)$ and
$H[p(y\mid\mathcal{D},f_\star=z)]=-\int q_z\log q_z$; inserting both in
Eq.~\eqref{eq:mes-mi} and dividing by $c_\ell$ gives Eq.~\eqref{eq:gain}. For
numerical evaluation, the substitution $u=\mu_\ell+\sigma_\ell\xi$ writes
$\int q_z\log q_z\,du=\int\phi(\xi)\,g_z(\xi)\,d\xi$ with
$g_z(\xi)=\bigl(\Phi(\cdot)/\Phi(\gamma_z)\bigr)\log q_z(\mu_\ell+\sigma_\ell\xi)$,
an integral against the standard normal weight, which Gauss--Hermite
quadrature evaluates.

\emph{Highest fidelity.} For $\ell=M$, $u=w$, so $\lambda_M=1$, $\sigma_{M\mid M}=0$ and $\Pr[w\le z\mid u]=\mathbf{1}[u\le z]$: $q_z$ is
the normal density truncated to $u\le z$,
$q_z(u)=\phi(t)/(\sigma_M\Phi(\gamma_z))$ with $t=(u-\mu_M)/\sigma_M$. Then
\begin{equation*}
  -\int q_z\log q_z
  =\log\bigl(\sigma_M\Phi(\gamma_z)\bigr)+\tfrac12\log(2\pi)+\tfrac12\,\mathbb{E}_{q_z}[t^2].
\end{equation*}
Under $q_z$, $t$ is a standard normal variable truncated to $t\le\gamma_z$.
Integrating by parts with $\phi'(t)=-t\phi(t)$,
\begin{equation*}
  \int_{-\infty}^{\gamma_z}t^2\phi(t)\,dt
  =\bigl[-t\phi(t)\bigr]_{-\infty}^{\gamma_z}+\int_{-\infty}^{\gamma_z}\phi(t)\,dt
  =-\gamma_z\phi(\gamma_z)+\Phi(\gamma_z),
\end{equation*}
so $\mathbb{E}_{q_z}[t^2]=1-\gamma_z\phi(\gamma_z)/\Phi(\gamma_z)$ and
$-\int q_z\log q_z=\log\bigl(\sqrt{2\pi e}\,\sigma_M\Phi(\gamma_z)\bigr)
-\gamma_z\phi(\gamma_z)/(2\Phi(\gamma_z))$. Subtracting from
$\log(\sqrt{2\pi e}\,\sigma_M)$ leaves
$\gamma_z\phi(\gamma_z)/(2\Phi(\gamma_z))-\log\Phi(\gamma_z)$, and the
expectation over $z$ gives the stated bracket. \hfill$\square$

\subsection[Entropy of the Gumbel distribution and Eq.\ (17)]{Entropy of the Gumbel distribution and Eq.~\eqref{eq:rtg}}

The density of $\mathcal{G}(a,b)$ is
$p(z)=b^{-1}\exp(-w-e^{-w})$ with $w=(z-a)/b$, and $w$ is a standard Gumbel
variable. Hence
$H=-\mathbb{E}[\log p(z)]=\log b+\mathbb{E}[w]+\mathbb{E}[e^{-w}]$. The
variable $e^{-w}$ has distribution function
$\Pr[e^{-w}\le s]=\Pr[w\ge-\log s]=1-e^{-s}$, a unit exponential, so
$\mathbb{E}[e^{-w}]=1$ and
$\mathbb{E}[w]=-\int_0^\infty\log s\,e^{-s}\,ds=\eul$. Therefore
$H=\log b+\eul+1$. Inserting this expression at $\mathcal{D}^{(\tau)}$ and at
$\mathcal{D}^{(L)}$ in Eq.~\eqref{eq:rtg-def}, the constant $\eul+1$ cancels and
Eq.~\eqref{eq:rtg} follows. \hfill$\square$

\section{Implementation details}
\label{app:impl}

This appendix describes the two-fidelity implementation behind every
experiment except Hartmann-6 with four fidelities. The
subscripts H and L denote the high and the low fidelity ($\ell=2$ and
$\ell=1$) and $\rho=\rho_1$. The last paragraph lists the changes for more
fidelities.

\paragraph{Surrogate.}
Each Kennedy--O'Hagan member is two single-task Gaussian processes (BoTorch,
input normalization and outcome standardization), ARD squared-exponential
kernels with a log-normal lengthscale prior ($\log 0.5$, scale $0.5$), Gaussian
likelihood with noise bounded below by $10^{-2}$ in standardized units. The fit
runs three rounds of \{50 Adam steps on the low-fidelity process at learning
rate $0.1$; residuals $Y_{\mathrm{H}}-\rho\,\mu_{\mathrm{L}}(X_{\mathrm{H}})$;
50 Adam steps on $\delta$; one Adam step on $\mathrm{logit}\,\rho$ minimizing
the squared error of $\rho\mu_{\mathrm{L}}+\mu_\delta$ on $Y_{\mathrm{H}}$\},
with $\rho$ and the lengthscales re-initialized from the member's own values at
every fit (no warm start). $\rho$ is the sigmoid of a free parameter, so it
lies in $(0,1)$, and with three steps per fit it stays close to its initial
value. Ensemble: $J=3$, $\rho$ initializations uniform in
$[0.3,0.95]$, lengthscale initializations equally spaced in $[0.18,1.36]$.
Fantasy conditioning keeps every hyperparameter and $\rho$ frozen: a
low-fidelity fantasy refits the low-fidelity process on the augmented
low-fidelity data and then $\delta$ on the recomputed residuals
$Y_{\mathrm{H}}-\rho\,\mu_{\mathrm{L}}(X_{\mathrm{H}})$; a high-fidelity
fantasy leaves the low-fidelity process untouched and refits $\delta$ alone
on the residuals augmented by $y-\rho\,\mu_{\mathrm{L}}(\xs)$.

\paragraph{Region of interest.}
Raw draws of 2000 uniform points; $\beta_t^{1/2}$ found by 40 bisection steps
so that the admitted fraction equals $0.10$ on the first draw; threshold
$\max\mathrm{LCB}_{j,t}$ fixed from that draw; up to 40 draws until 600 points
are admitted, topped up from an unfiltered draw if fewer are found.

\paragraph{Rollouts.}
Per member and loop: $K=40$ rollouts of $L=8$ steps, 14 with the MES teacher,
13 with the cost-balanced teacher and 13 with the random teacher, $JK=120$
trajectories in all. MES teacher: 10 Thompson samples of
$f_\star$ over the pool, high-fidelity gain in closed form, low-fidelity gain by
32-node Gauss--Hermite quadrature, flat argmax of the cost-normalized gains.
Random teacher: uniform pool index, fidelity by a fair coin. Cost-balanced
teacher: $L_{\mathrm{high}}=\max(1,\lfloor L/(1+c_M/c_1)\rfloor)$ and
$L_{\mathrm{low}}=\max(1,\mathrm{round}(L_{\mathrm{high}}\,c_M/c_1))$, the phase
continued from the last five real fidelities; when $c_M/c_1\ge L$ a rollout
can hold a single phase. Minimum high-fidelity
share per rollout $0.25$, enforced from the second step on by switching the
fidelity and keeping the location. Gains are clipped at zero. Fantasies sampled from the posterior with observation
noise.

\paragraph{Labels and targets.}
$b_\tau$ from the Gumbel scale (maximum-likelihood fit) of 100 Thompson samples
of $\max_{\mathcal{C}}\fH$; $R_\tau=\log b_\tau-\log b_L$; $\btg_\tau$ the
backward cumulative step cost. Return target
$\max(\max_{\text{batch}}R_0,\ \tfrac12\,\text{running max})$; the running
maximum starts at 0, so the target is never negative. Budget target the batch
mean of $\btg_0$.

\paragraph{Transformer.}
Four tokens per step, embedding width 128, learned position embedding, 4 encoder
layers, 4 heads, feed-forward width 512, dropout $0.1$, causal mask, readout
from the state token. Location head: linear--ReLU--linear, output clamped to
$[0,1]^d$, $L_1$ loss. Fidelity head: linear--ReLU--linear--sigmoid, binary
cross-entropy with weight 1 (a softmax with cross-entropy for $M>2$). AdamW, learning rate $10^{-4}$, weight decay
$10^{-5}$, full batch, 10 epochs per real iteration, weights carried over
between iterations. Inference: one token at the real state, timestep 0, zero
action placeholder; fidelity sampled from the head; first two real queries at
high fidelity.

\paragraph{Episodes.}
Surprise threshold $\kappa=1.25$, for which a correct surrogate ends an
episode at a given query with probability $0.21$; surprise and the real state
computed from the first ensemble member; episode length starts at $E=1$ and is
capped at $L=8$; $b_e$ is fitted to 2000 samples on a candidate pool held
fixed within an episode.

\paragraph{State.}
Dimension $d+5+4R$ with $R=10$ Sobol reference points fixed per run: standardized
best high-fidelity value; number of real high-fidelity observations divided by
the iteration cap of 4000; normalized best position ($d$);
recent high-fidelity fraction (last five real choices); cost ratio; a flag
reserved for deep-kernel mode (always 0); and at each reference point the
standardized high-fidelity mean, $\sigma_{\mathrm{H}}/\sigma_y$, and the
cost-normalized MES gains at high and low fidelity, with $f_\star$ samples drawn
once per model and iteration from a fixed 200-point Sobol pool (64 samples).

\paragraph{More fidelities.}
The runs with $M>2$ use the same components with these differences. The
surrogate is a chain of $M$ Gaussian processes whose $M-1$ couplings take one
Adam step per round on the sum of the squared errors of all fidelities. The
random teacher draws the fidelity uniformly from the $M$ fidelities. The
cost-balanced teacher alternates between the lowest and the highest fidelity
only. The minimum share applies to the highest fidelity. The fidelity head is
a softmax over the $M$ fidelities. The state has dimension $d+2M+1+(2+M)R$:
the recent share of each fidelity above the lowest, the cost ratios
$c_\ell/c_M$, and at each reference point the gain per cost of every
fidelity.

\section{Experimental details}
\label{app:setup}

\paragraph{Benchmarks, costs and initial designs.}
Table~\ref{tab:benchmarks} lists the problems. Costs are in units of one
evaluation at the lowest fidelity. The initial design is a Latin hypercube per
fidelity, drawn from the seed and shared by all multi-fidelity methods; its
cost is not counted in the budget. SF-\dro\ starts from a design of the same
number of highest-fidelity points. The low fidelity of Hartmann-6 keeps the
form of the high fidelity and takes the coefficient vector of the low
fidelity in \citet{vanrijn2020mf2}. The
four-fidelity design of Hartmann-6 costs 93, as the two-fidelity design, and
is shared by \method, MF-MES and MF-GP-UCB; the highest-fidelity points are
those of the two-fidelity runs.

\begin{table}[ht]
\centering
\caption{Benchmarks. Costs and initial-design sizes are listed from the lowest
to the highest fidelity.}
\label{tab:benchmarks}
\begin{tabular}{lcccc}
\toprule
Benchmark & Dimension & Fidelities & Costs & Initial design \\
\midrule
Currin & 2 & 2 & 1, 3 & 15, 5 \\
Hartmann-6 & 6 & 2 & 1, 8 & 45, 6 \\
Hartmann-6, four fidelities & 6 & 4 & 1, 2, 4, 8 & 15, 7, 4, 6 \\
Borehole & 8 & 2 & 1, 2 & 20, 10 \\
Ackley & 10 & 2 & 1, 5 & 30, 10 \\
Band gap & 7 & 2 & 1, 10 & 21, 7 \\
\bottomrule
\end{tabular}
\end{table}

\paragraph{Protocol.}
Seeds 42 to 51. A run stops at the first query that brings the cost after the
initial design to $B=400$. Regret is read from the query trace at matched
cost, with one routine for every method. The band-gap regret is relative to
the best compound in the pool ($1.3996$). Table~\ref{tab:final} gives the
regret at cost 400 behind Figures~\ref{fig:main} and~\ref{fig:bandgap}.

\begin{table}[ht]
\centering
\caption{Simple regret at cost 400 (\% of $\lvert f_\star\rvert$; Ackley
absolute), mean $\pm$ standard error over ten seeds. Lowest mean per column in
bold.}
\label{tab:final}
\setlength{\tabcolsep}{3.5pt}
\small
\begin{tabular}{lccccc}
\toprule
Method & Currin & Hartmann-6 & Borehole & Ackley & Band gap \\
\midrule
\method & $0.001\pm0.001$ & $3.92\pm0.64$ & $1.50\pm0.21$ & $\mathbf{2.16\pm0.12}$ & $\mathbf{11.10\pm2.19}$ \\
MF-MES & $0.000\pm0.000$ & $\mathbf{2.90\pm0.48}$ & $1.37\pm0.12$ & $5.05\pm0.41$ & $36.50\pm9.72$ \\
MF-GP-UCB & $0.002\pm0.002$ & $24.50\pm5.89$ & $\mathbf{0.00\pm0.00}$ & $7.66\pm0.59$ & $17.59\pm6.40$ \\
MF-MI-Greedy & $\mathbf{0.000\pm0.000}$ & $40.13\pm5.78$ & $22.37\pm2.24$ & $6.60\pm0.31$ & $11.75\pm2.86$ \\
MF-EI & $0.026\pm0.013$ & $39.91\pm11.41$ & $10.78\pm0.65$ & $4.78\pm0.10$ & $26.49\pm10.86$ \\
SF-\dro & $0.005\pm0.003$ & $8.65\pm1.18$ & $14.13\pm0.24$ & $3.00\pm0.10$ & $25.58\pm5.27$ \\
\bottomrule
\end{tabular}

\end{table}

\paragraph{Configurations of the discussion experiments.}
Unless stated, the runs of Section~\ref{sec:discussion} use the configuration
of Appendix~\ref{app:impl} with one component changed. Teacher mixes
(Figure~\ref{fig:teacher}a,d) keep 40 rollouts per ensemble member: MES only
(40); MES and random (20, 20); MES, MF-GP-UCB and random (14, 13, 13); MES,
cost-balanced, EI and random (10 each). The MF-GP-UCB teacher runs the
baseline's own surrogate and optimizer on the data of the rollout; the EI
teacher queries the highest fidelity at the pool maximizer of expected
improvement. The returns of Figure~\ref{fig:teacher}b,e are pooled over all
training loops; those of the MF-GP-UCB and EI teachers come from the runs
that contain them. The random-share sweep (Figure~\ref{fig:teacher}c,f) and
Figure~\ref{fig:episode} use MES and random teachers; the sweep also uses one
real query per loop and a state that additionally lists the surrogate
hyperparameters, and the Borehole sweep was run to cost 200. The improvement return is the increase of
the best simulated highest-fidelity value from step $\tau$ to the end of the
rollout.

\section{Baseline implementations and fairness}
\label{app:baselines}

\paragraph{MF-MES.}
The authors' implementation \citep{takeno2020mfmes} is run unmodified from the
public repository on our initial designs, costs and budget. It takes the
number of fidelities as an argument, which is how the four-fidelity runs are
made.

\paragraph{MF-GP-UCB.} Our implementation of
\citet{kandasamy2016mfgpucb}: one isotropic Gaussian process per fidelity with
fixed noise, prior mean set to the largest initial value plus twice the range
of the initial values, acquisition maximized from 200 uniform points followed
by a bounded local optimizer, and the fidelity thresholds of the original
updated during the run. With four fidelities the same rules apply to each
pair of adjacent fidelities, as in the original.

\paragraph{MF-MI-Greedy.} Our implementation of \citet{song2019mfmigreedy}:
a joint additive surrogate refitted after every query.

\paragraph{MF-EI.} Augmented expected improvement \citep{huang2006mfei} on the
Kennedy--O'Hagan surrogate with the correlation, noise and cost factors of the
original.

\paragraph{Single-fidelity reference.} SF-\dro: the single-fidelity method of
\citet{zhang2025dro} with its own initial design.

\end{document}